\documentclass[10pt,twocolumn,letterpaper]{article}

\usepackage[pagenumbers]{cvpr} 

\usepackage{array}
\usepackage{booktabs}
\usepackage{multirow}
\usepackage[table]{xcolor}
\usepackage{tabularx}
\usepackage[most]{tcolorbox}
\usepackage{algorithm}
\usepackage{algpseudocode}
\usepackage{amsmath}
\usepackage{colortbl}

\usepackage{graphicx}
\usepackage{subcaption}
\usepackage{placeins}

\definecolor{copcStrong}{HTML}{B22233}
\definecolor{copcMild}{HTML}{F6B596}

\usepackage{amsmath}

\definecolor{tableTwoStrong}{HTML}{F7CBA2}
\definecolor{tableTwoLight}{HTML}{FDE9CF}

\providecommand{\RealWhiteRow}{}
\renewcommand{\RealWhiteRow}{%
    \arrayrulecolor{white}%
    \specialrule{0.3pt}{0.5pt}{0.5pt}%
    \arrayrulecolor{black}%
}

\providecommand{\RealBlackRow}{}
\renewcommand{\RealBlackRow}{%
    \arrayrulecolor{black}%
    \specialrule{0.3pt}{0.5pt}{0.5pt}%
}

\providecommand{\RealBottomRow}{}
\renewcommand{\RealBottomRow}{%
    \arrayrulecolor{black}%
    \specialrule{0.9pt}{0.5pt}{0pt}%
}

\newcommand{\RealTableSetup}{%
    \fontsize{8}{9.2}\selectfont
    \renewcommand{\arraystretch}{1.00}%
    \setlength{\extrarowheight}{0pt}%
    \setlength{\tabcolsep}{0.5pt}%
    \setlength{\fboxsep}{0pt}%
    \setlength{\arrayrulewidth}{0.3pt}%
    \setlength{\heavyrulewidth}{0.9pt}%
    \setlength{\lightrulewidth}{0.4pt}%
    \setlength{\cmidrulewidth}{0.3pt}%
    \setlength{\aboverulesep}{1.3pt}%
    \setlength{\belowrulesep}{1.3pt}%
    \arrayrulecolor{black}%
}

\definecolor{RealHighlight}{HTML}{F7CBA2}

\newcommand{\RealCOPC}[1]{%
    \colorbox{RealHighlight}{%
        \makebox[\linewidth][c]{\strut\textbf{#1}}%
    }%
}

\newcommand{\RealCenter}[1]{%
    \makebox[\linewidth][c]{#1}%
}

\newcommand{\RealTaskHead}[1]{%
    \multirow[c]{3}{=}[-2.90pt]{%
        \centering\textbf{#1}%
    }%
}

\ifdefined\pdfinclusioncopyfonts
\fi

\definecolor{cvprblue}{rgb}{0.21,0.49,0.74}
\usepackage[pagebackref,breaklinks,colorlinks,allcolors=cvprblue]{hyperref}

\def\confName{CVPR}
\def\confYear{2027}

\title{When the Robot's Eye is Captured: Diagnosing and Suppressing Object-Anchored Visual Shortcuts in Deployed Robot Foundation Models}

\author{
Xiyue Xu$^{1}$, Xuanhan Wang$^{1}$, Taotao Lu$^{1}$,Duo Peng$^{1}$,Pengpeng Zeng$^{1}$\\Ying Cheng$^{1}$,
Peng-Fei Zhang$^{1}$, Yinjie Lei$^{2}$, Jingkuan Song$^{1}$\\[0.6em]
\textsuperscript{1}Tongji University
\qquad
\textsuperscript{2}Sichuan University
}

\begin{document}
\maketitle
\begin{abstract}
Robot foundation models (RFMs) have made remarkable progress in general-purpose robotic manipulation, yet our empirical analysis shows that such models acquire object-anchored visual shortcuts, driven by the frequent co-occurrence of affordance-rich objects with contact-rich actions in training data. In open-world settings, these objects often appear only as task-irrelevant distractors, capturing attention and degrading manipulation sharply.
To address this issue, we introduce \textbf{COPC (Contact-Object Preference Calibrator)}, a training-free plug-in for any RFM that redirects robot from contact-object preference to the instructed target, counteracting adverse effect of learned shortcuts, with no retraining required. 
Specifically, COPC first probes a RFM with semantically inconsistent language prompts and treats the regions that remain highly activated in RFM across all prompts as shortcut candidates, since no instruction alone can account for that activation. Then, semantic grounding of the instruction-referred region supplies the counter-evidence of what the task actually needs. Guided jointly by this candidate saliency and task-grounded evidence, COPC suppresses the biased response and redirects robot from visual shortcuts to task-relevant objects. 
Experiments on mainstream RFMs, including vision-language-action models (VLAs) and world-action models (WAMs), show that COPC reduces shortcut-driven attention and significantly improves robustness of existing RFMs in simulation and real-world scenes for reliable robot control. 

\end{abstract}    
\section{Introduction}
\label{sec:intro}

Developing robot foundation models (RFMs) that generalize across diverse manipulation tasks remains a long-standing challenge in robotics~\cite{pmlr-v164-jang22a}. Much of the recent progress has come from Vision-Language-Action (VLA) models, which predict robot actions directly from visual observations and language instructions~\cite{pmlr-v270-kim25c,BlackK-RSS-25,pmlr-v305-black25a,pmlr-v305-wen25b}. These policies, however, struggle with unfamiliar physical motions in novel environments~\cite{ye2026worldactionmodelszeroshot}. World Action Models (WAMs) address this limitation by aligning action generation with predicted scene changes, which improves the handling of unfamiliar physical interactions~\cite{ZhuC-RSS-25,LiS-RSS-25,kim2025cosmospolicy,ye2026worldactionmodelszeroshot}. Despite their different modeling approaches, both families of RFMs rely on task-relevant visual information in the observation to guide action generation.

\begin{figure*}[t]
    \centering
    \includegraphics[width=0.99\textwidth]{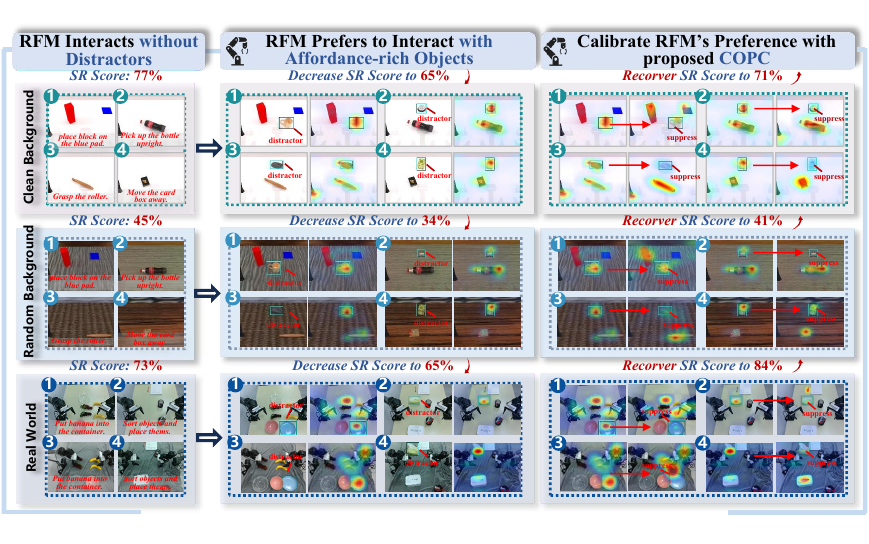}

    \caption{\textbf{Overview:} Affordance-rich objects that no instruction refers to easily capture the RFM's attention and break an otherwise working policy, significantly degrading manipulation performance. The proposed Contact-Object Preference Calibrator (COPC) suppresses this shortcut response and redirects the RFM's attention to task-relevant objects, recovering performance to nearly its original level. Extensive experiments in simulation with clean and randomized backgrounds, and on a real-world robot, demonstrate the effectiveness of COPC.}
    \label{fig:shortcut_attention}
\end{figure*}

This reliance, however, does not always translate into behavior that matches the instruction~\cite{zhang2026restoring}. As shown in Fig.~\ref{fig:shortcut_attention}, when task-irrelevant yet \textbf{affordance-rich objects} enter the scene, existing RFMs interact with them instead of objects the instruction implies, and their contact actions are directed toward the distractors, then dropping manipulation performance sharply~\cite{fang2026when,Hancock_2025_ICRA}. We refer to this failure mode as \textbf{object-anchored visual shortcuts}. This bias is acquired rather than designed, since affordance-rich objects frequently co-occur with contact-rich actions in the training data~\cite{pmlr-v305-xing25a,pmlr-v155-zolna21a}.
To locate this behavior mode inside the model, we visualize the internal attention of existing RFMs over input image regions. As illustrated in Fig.~\ref{fig:shortcut_attention}, we compare the behavior of an existing RFM (e.g., Lingbot-VLA2.0) in two settings, with and without a distractor in the scene. The visualizations show that attention shifts readily from the instructed object to the distractors, and that this shift is what steers the robot toward the task-irrelevant object. A straightforward remedy would be to finetune the RFM with contrastive learning on open-world data covering diverse objects, yet additional training at deployment time incurs substantial computational cost. This raises a central question: \textbf{\textit{Can we identify object-anchored visual shortcuts and redirect attention toward task-relevant cues without retraining deployed RFMs?}}

To answer this question, we propose \textbf{Contact-Object Preference Calibrator (COPC)}, a training-free and plug-and-play calibrator for debiased robotic manipulation. Given a deployed RFM, COPC presents the same visual scene under multiple semantically inconsistent instructions and records the corresponding language-to-visual cross-attention responses. Regions that remain highly activated across all instructions are treated as shortcut candidates, since no single instruction can account for such activation. COPC then uses the original instruction to localize task-relevant objects and constructs a semantic mask over that region. Combining candidate saliency with this mask, it redistributes attention from shortcut candidates toward task-relevant regions, which suppresses the interference of task-irrelevant objects during action generation while concentrating attention on the visual evidence the instruction actually refers to.
Our contributions are summarized as follows:

\begingroup
\setlength{\fboxsep}{4pt}
\setlength{\fboxrule}{0.4pt}
\begin{itemize}
    \setlength{\itemsep}{4pt}
    \setlength{\topsep}{2pt}
    \item \textbf{A Systematic Study of Deployed RFMs.} We identify \emph{object-anchored visual shortcuts} learned by existing RFMs, a failure mode that accounts for their poor generalization in instruction following.
    \item \textbf{A Training-free Solution to Debiased Policies.} We propose the Contact-Object Preference Calibrator (COPC), a plug-and-play module that diagnoses and corrects shortcut-driven behavior in any RFM without retraining.
    \item \textbf{Experiments and Findings.} Extensive experiments on mainstream VLAs and WAMs, in simulation and on real robots, provide concrete guidance for removing visual shortcuts and show that COPC, built on this guidance, restores manipulation success to near distractor-free level.
\end{itemize}
\endgroup
\section{Related Work}
\label{sec:related_work}

\noindent\textbf{Robot Foundation Models.}
RFMs aim to achieve general-purpose manipulation across diverse tasks through large-scale pretraining and robot demonstrations. Early works such as RT-1~\cite{Brohan-RSS-23} and RT-2~\cite{pmlr-v229-zitkovich23a} advanced the development of robot policies based on large-scale data and vision-language pretraining. Subsequently, Open X-Embodiment~\cite{OpenX24}, Octo~\cite{Ghosh-RSS-24}, and OpenVLA~\cite{pmlr-v270-kim25c} further explored generalist policy learning across different robot embodiments. Building on these efforts, models such as $\pi_0$~\cite{BlackK-RSS-25}, $\pi_{0.5}$~\cite{pmlr-v305-black25a}, and DexVLA~\cite{pmlr-v305-wen25b} have continued to advance the action-generation capabilities of VLA models. Meanwhile, another line of research incorporates future world-state prediction into robot action generation. From early video-prediction approaches such as UniPi~\cite{Du2023UniPi} and GR-1~\cite{Wu2024GR1}, to joint video-action modeling frameworks such as UWM~\cite{ZhuC-RSS-25} and UVA~\cite{LiS-RSS-25}, and further to recent works such as Cosmos Policy~\cite{kim2025cosmospolicy}, DreamZero~\cite{ye2026worldactionmodelszeroshot}, LingBot-VA~\cite{Zhang2026LingBotVA2}, and WSA~\cite{Jiang2026WSA}, these studies have progressively explored the use of future visual or spatial state modeling to guide robot action generation.

\noindent\textbf{Visual Bias and Debiasing in Robot Policies.}
Prior studies have shown that deep models can exploit spurious correlations in training data and develop shortcut behaviors~\cite{Geirhos2020Shortcut,Kim_2019_CVPR}, while robot policies are also affected by dataset diversity, fragmentation, and visual priors~\cite{pmlr-v305-xing25a,fang2026when}. To address these issues, BYOVLA~\cite{Hancock_2025_ICRA} edits task-irrelevant visual regions to reduce distractor interference, PCD~\cite{Wu2026PCD} contrasts action distributions to reduce reliance on spurious visual correlations, and IGAR~\cite{zhang2026restoring} restores the influence of language instructions through inference-time attention recalibration. In addition, LIBERO-Plus~\cite{Fei_2026_CVPR} evaluates VLA robustness under diverse perturbations, while VEA~\cite{liu2026seeing} reveals the gap between visual attention and effective evidence utilization. Unlike these works, COPC focuses on object-anchored visual shortcuts induced by task-irrelevant yet affordance-rich objects, mitigating their interference with action generation through candidate saliency identification, task-relevant region protection, and mass-preserving attention reweighting.
\section{Proposed Method}
\label{sec:method}

In this section, we present COPC, our training-free, plug-and-play attention recalibration framework to mitigate object-anchored visual shortcuts in deployed RFMs. We first introduce the action-generation interfaces of robot foundation models and a unified representation of visual attention in Section~\ref{subsec:preliminaries}, followed by the core mechanisms and inference procedure of COPC in Section~\ref{subsec:copc}.

\begin{figure*}[t]
    \centering
    \includegraphics[width=0.8\textwidth]{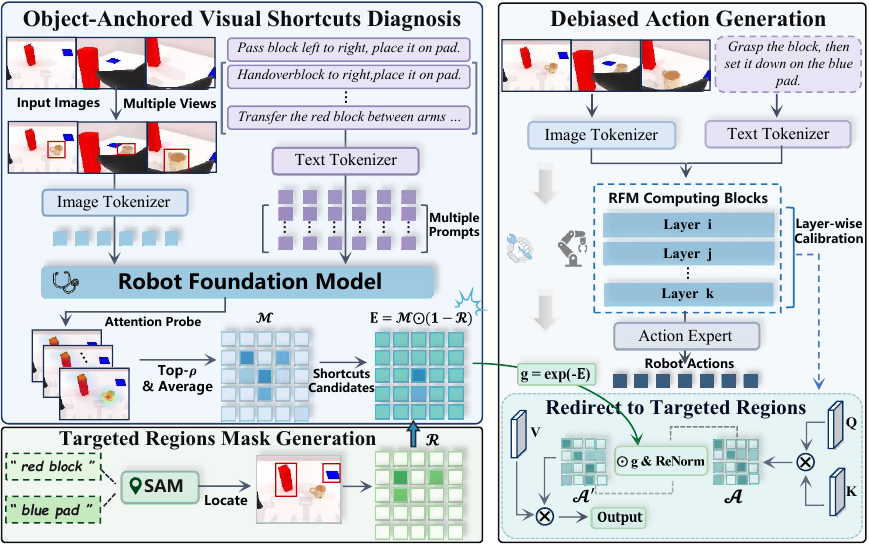}
    \caption{Overview of our proposed \textbf{COPC} approach. COPC aggregates language-to-visual attention responses under multiple auxiliary prompts to identify potentially biased regions, while using SAM~3 with the task instruction to segment task-relevant objects and construct a task-region coverage map. It then combines the candidate saliency and task-region coverage maps to compute attenuation weights and performs mass-preserving visual-attention reweighting during policy inference.}
\label{fig:overview}
\end{figure*}

\subsection{Preliminaries}
\label{subsec:preliminaries}

\noindent\textbf{Robot Foundation Model Interface.}
At each time step $t$, given multi-view observations $\mathcal{I}_t=\{I_t^c\}_{c=1}^{N_c}$, robot state $s_t$, and task instruction $\ell_t$, the robot policy generates an action or action sequence
as follows~\cite{Wu2026PCD,Marza_2024_CVPR,Ma_2024_CVPR}:
\begin{equation}
    \mathbf{A}_t
    \sim
    \pi_{\theta}
    \left(
        \cdot
        \mid
        \mathcal{I}_t,s_t,\ell_t
    \right),
    \label{eq:rfm-policy}
\end{equation}
where $\pi_{\theta}$ denotes the pretrained policy, and $\mathbf{A}_t$ represents the generated action or action sequence. Depending on their action-generation mechanisms, we consider two representative types of robot policies: VLAs that predict actions from visual observations and language instructions~\cite{pmlr-v270-kim25c,BlackK-RSS-25,pmlr-v305-black25a,pmlr-v305-wen25b}, and WAMs that incorporate future-state prediction into action generation~\cite{ZhuC-RSS-25,LiS-RSS-25,kim2025cosmospolicy,ye2026worldactionmodelszeroshot,Zhang2026LingBotVA2,Jiang2026WSA}.

\noindent\textbf{Visual-Token Attention.}
Given the multi-view visual observations at time step $t$, the visual encoder maps each view into a sequence of visual tokens. Let $\mathcal{V}_t^c$ denote the visual token set of view $c$, then $\mathcal{V}_t=\bigcup_{c=1}^{N_c}\mathcal{V}_t^c$
denoting the tokens across all views. Following scaled dot-product attention~\cite{Vaswani2017Attention}, the attention logit for query $q$ and key $k$
at layer $\ell$ is defined as:
\begin{equation}
    Z_{q,k}^{\ell,h}
    =
    \frac{
        \left\langle Q_q^{\ell,h},K_k^{\ell,h}\right\rangle
    }{
        \sqrt{d_h}
    },
    \label{eq:attention-logits}
\end{equation}
where $Q_q^{\ell,h}$ and $K_k^{\ell,h}$ are the query and key vectors at attention head $h$, and $d_h$ denotes their feature dimension. The attention weights are then obtained by applying softmax over the valid key set $\mathcal{K}_t(q)$:
\begin{equation}
    A_{q,k}^{\ell,h}
    =
    \frac{
        \exp(Z_{q,k}^{\ell,h})
    }{
        \displaystyle
        \sum_{j\in\mathcal{K}_t(q)}
        \exp(Z_{q,j}^{\ell,h})
    }.
    \label{eq:attention-weights}
\end{equation}
In particular, we denote attention from language queries to visual tokens as $A^{L\rightarrow V}$.

\subsection{Contact-Object Preference Calibrator (COPC)}
\label{subsec:copc}

As illustrated in Fig.~\ref{fig:overview}, the core idea of COPC is to identify potentially biased regions that attract the model's attention, protect task-relevant visual regions, and recalibrate visual attention accordingly. To achieve this goal, we needs to address the following three questions:
\par\smallskip

\begingroup
    \setlength{\fboxsep}{5.5pt}
    \setlength{\fboxrule}{0.44pt}

    \noindent\fbox{%
        \parbox{\dimexpr1.01\linewidth-2\fboxsep-2\fboxrule\relax}{%
            \raggedright
            \itshape
            \setlength{\parindent}{0pt}
            \setlength{\parskip}{0pt}

            (1) How can potentially biased regions be identified?
            \par\smallskip

            (2) Which visual regions are task-relevant and should be protected?
            \par\smallskip

            (3) What attention reweighting strategy can attenuate biased responses?
            \par
        }%
    }%
    \par
\endgroup

\smallskip

\noindent\textbf{Multi-Prompt Saliency Aggregation.}
To address the first question, COPC aggregates $A^{L\rightarrow V}$ responses across selected visual heads and layers for each auxiliary prompt, yielding a visual response map $F_n$. Each map is then normalized using min-max normalization, followed by per-view Top-$\rho$ selection to produce a sparse saliency map $S_n$. Finally, the sparse maps are averaged to obtain the candidate saliency map:
\begin{equation}
    M_k
    =
    \frac{1}{N}
    \sum_{n=1}^{N} S_{n,k},
    \label{eq:aggregated-saliency}
\end{equation}
where $N$ is the number of auxiliary prompts.

\noindent\textbf{Instruction-Conditioned Region Protection.}
To protect visual information essential to task execution during attention recalibration, COPC identifies task-relevant objects based on the original task instruction and employs SAM~3~\cite{carion2026sam3} to obtain the corresponding segmentation masks. Specifically, object phrases extracted from the task instruction are used as concept prompts for SAM~3 to identify task-relevant regions in each view, which are merged into the corresponding task-region mask $U_t^c$. Subsequently, based on the spatial mapping between visual tokens and image regions, COPC computes the overlap ratio between each token's corresponding image region and the task-region mask, yielding a task-region coverage map $R$:
\begin{equation}
    R_k
    =
    \frac{
        \operatorname{Area}(\Omega_k^c\cap U_t^c)
    }{
        \operatorname{Area}(\Omega_k^c)
    },
    \label{eq:task-region-coverage}
\end{equation}
where $\Omega_k^c$ denotes the image region corresponding to visual token $k$ in view $c$, and $R_k\in[0,1]$ measures the proportion of the token's image region covered by task-relevant regions. The resulting coverage map provides task-conditioned protection information for subsequent attention recalibration.

\noindent\textbf{Mass-Preserving Attention Reweighting.}
Given the candidate saliency map $M$ and the task-region coverage map $R$, COPC jointly uses them to determine the attenuation applied to each visual token. Tokens with high saliency and low task-region coverage receive stronger attenuation, while task-relevant regions are protected according to their coverage. The exponential attenuation factor is defined as:
\begin{equation}
    g_k
    =
    \exp\left[-M_k(1-R_k)\right].
    \label{eq:exponential-attenuation}
\end{equation}
Directly applying this factor to the original attention weights changes the total attention mass allocated to visual tokens. To prevent this, COPC introduces a normalization factor to reweight the attention between the selected language queries under the original task instruction and the visual tokens:
\begin{equation}
    A_{q,k}^{\prime\,\ell,h}
    =
    \frac{
        \displaystyle\sum_{j\in\mathcal{V}_t}
        A_{q,j}^{\ell,h}
    }{
        \displaystyle\sum_{j\in\mathcal{V}_t}
        A_{q,j}^{\ell,h}g_j
    }
    A_{q,k}^{\ell,h}g_k.
    \label{eq:reweighted-attention}
\end{equation}
Here, $A_{q,k}^{\ell,h}$ and $A_{q,k}^{\prime\,\ell,h}$ denote the original and recalibrated attention weights, respectively. This normalization preserves the total attention mass allocated to all visual tokens for each intervened language query. Consequently, COPC selectively attenuates attention responses to potentially biased regions while redistributing relative attention across visual regions, reducing the interference of biased objects with action generation.

\noindent\textbf{Inference with COPC.}
For each policy invocation, COPC first constructs a candidate saliency map $M$ using auxiliary instructions and generates a task-region coverage map $R$ from the current visual observations and task instruction. These two maps are then combined to compute the attention attenuation weights, which are used to perform mass-preserving reweighting of language-to-visual attention during the original policy inference. The policy subsequently continues its native action-generation process using the recalibrated attention to produce robot actions. The pseudo code of COPC is presented in Algorithm~\ref{alg:copc}. Additional implementation details are provided in Appendix~\ref{app:implementation}.

\begin{algorithm}[t]
\caption{COPC: Contact-Object Preference Calibrator}
\label{alg:copc}
\begin{algorithmic}[1]
\Require Frozen policy $\pi_\theta$; observation $\mathcal I_t$;
robot state $s_t$; instruction $\ell_t$;
auxiliary prompts $\mathcal P=\{p_n\}_{n=1}^{N}$;
selected visual heads $\mathcal H_v$
\Ensure Robot action $\mathbf A_t$

\State $M \gets \operatorname{Agg}_{\rho}
\left(\{A_{\mathcal H_v}^{L\to V}(\mathcal I_t,p_n)\}_{n=1}^{N}\right)$
\Comment{Eq.~\ref{eq:aggregated-saliency}}

\State $R \gets \operatorname{TokenCoverage}
\left(\operatorname{SAM3}(\mathcal I_t,\mathcal E(\ell_t))\right)$

\State $g_k \gets \exp[-M_k(1-R_k)]$

\State $\widetilde A^{L\to V} \gets
\operatorname{MPReweight}(A^{L\to V},g)$
\Comment{Eq.~\ref{eq:reweighted-attention}}

\State $\mathbf A_t \gets
\pi_\theta(\mathcal I_t,s_t,\ell_t;\widetilde A^{L\to V})$

\State \Return $\mathbf A_t$
\end{algorithmic}
\end{algorithm}

\section{Experiments}
\label{sec:experiments}


\begin{table}[t]
    \centering
    \caption{Shape-based taxonomy and risk ranking of the
    24 selected distractor object categories. Frequency sums the frequencies
    of all listed objects within each group.}
    \label{tab:distractor_taxonomy}

    \begingroup

    \fontsize{8}{9.2}\selectfont
    \renewcommand{\arraystretch}{1.08}
    \setlength{\extrarowheight}{0pt}
    \setlength{\tabcolsep}{2pt}

    \setlength{\arrayrulewidth}{0.3pt}
    \setlength{\heavyrulewidth}{0.9pt}
    \setlength{\lightrulewidth}{0.4pt}
    \setlength{\aboverulesep}{1.3pt}
    \setlength{\belowrulesep}{1.3pt}
    \arrayrulecolor{black}

    \renewcommand{\tabularxcolumn}[1]{m{#1}}

    \def\TaxObj#1#2{\mbox{#2~#1}}

    \begin{tabularx}{\columnwidth}{
        @{}
        >{\centering\arraybackslash}m{1.45cm}
        |
        >{\fontsize{7.5}{8.6}\selectfont
          \raggedright\arraybackslash}X
        |
        >{\centering\arraybackslash}m{0.85cm}
        |
        >{\centering\arraybackslash}m{0.55cm}
        @{}
    }

        \toprule

        \shortstack[c]{\textbf{Distractor}\\\textbf{Category}} &
        \multicolumn{1}{c|}{\textbf{Included Objects}} &
        \shortstack[c]{\textbf{Freq.}} &
        \textbf{Risk} \\

        \midrule

        \shortstack[c]{\textbf{Irregular}\\\textbf{Objects}} &
        \TaxObj{Mouse}{047};
        \TaxObj{Playing Cards}{081};
        \TaxObj{French Fries}{005};
        \TaxObj{Sauce Can}{105};
        \TaxObj{Bread}{075} &
        436 &
        \textbf{L4} \\

        \midrule

        \shortstack[c]{\textbf{Elongated}\\\textbf{Objects}} &
        \TaxObj{Can}{071};
        \TaxObj{Shoe}{041};
        \TaxObj{Bottle}{001};
        \TaxObj{Phone}{077};
        \TaxObj{Toy Car}{057};
        \TaxObj{Pill Bottle}{080};
        \TaxObj{Bell}{050} &
        710 &
        \textbf{L3} \\

        \midrule

        \shortstack[c]{\textbf{Bulky}\\\textbf{Objects}} &
        \TaxObj{Hamburg}{006};
        \TaxObj{Roller}{102};
        \TaxObj{Stapler}{048};
        \TaxObj{Shoe Box}{007};
        \TaxObj{Mug}{039};
        \TaxObj{Seal}{100};
        \TaxObj{Bread Basket}{076} &
        449 &
        \textbf{L2} \\

        \midrule

        \shortstack[c]{\textbf{Upright}\\\textbf{Objects}} &
        \TaxObj{Tea Box}{112};
        \TaxObj{Cup}{021};
        \TaxObj{Microphone}{018};
        \TaxObj{Payment Sign}{070};
        \TaxObj{Phone Stand}{078} &
        287 &
        \textbf{L1} \\

        \bottomrule

    \end{tabularx}
    \endgroup
\end{table}

\begin{table*}[t]
    \centering
    \caption{Investigation of impact of affordance-rich distractor in clean background. RFMs with and without COPC are compared under single-distractor settings. $\overline{\mathrm{SR}}$ denotes the average success rate across the four distractor groups.}
    \label{tab:clean_clutter_results}

    \begingroup

    \fontsize{7.5}{8.5}\selectfont
    \renewcommand{\arraystretch}{0.98}
    \setlength{\extrarowheight}{0pt}

    \setlength{\tabcolsep}{0.5pt}
    \setlength{\fboxsep}{0pt}

    \setlength{\arrayrulewidth}{0.3pt}
    \setlength{\heavyrulewidth}{0.9pt}
    \setlength{\lightrulewidth}{0.4pt}
    \setlength{\cmidrulewidth}{0.3pt}
    \setlength{\aboverulesep}{1.0pt}
    \setlength{\belowrulesep}{1.0pt}
    \arrayrulecolor{black}

    \definecolor{TIIstrong}{HTML}{F7CBA2}
    \definecolor{TIIlight}{HTML}{FDE9CF}

    \def\TIIhigh#1{%
        \colorbox{TIIstrong}{%
            \makebox[\linewidth][c]{\strut\textbf{#1}}%
        }%
    }

    \def\TIIlow#1{%
        \colorbox{TIIlight}{%
            \makebox[\linewidth][c]{\strut\textbf{#1}}%
        }%
    }

    \def\TIIgap{%
        {\color{white}\vrule width 0.3pt}%
    }

    \def\TIIhead#1{%
        \multirow[c]{2}{=}[-1.15pt]{%
            \centering #1%
        }%
    }

    \def\TIIcenter#1{%
        \makebox[\linewidth][c]{#1}%
    }

    \begin{tabularx}{\textwidth}{
        @{}
        >{\raggedright\arraybackslash}p{4.25cm}
        |
        >{\centering\arraybackslash}p{2.50cm}
        |
        >{\centering\arraybackslash}X
        !{\TIIgap}
        >{\centering\arraybackslash}X
        !{\TIIgap}
        >{\centering\arraybackslash}X
        !{\TIIgap}
        >{\centering\arraybackslash}X
        |
        >{\centering\arraybackslash}p{1.60cm}
        @{}
    }

        \toprule

        \TIIhead{\TIIcenter{\textbf{Model}}} &
        \TIIhead{%
            \TIIcenter{%
                \begin{tabular}[c]{@{}c@{}}
                    \textbf{Clean BG}\\
                    \textbf{w/o Distractor}
                \end{tabular}%
            }%
        } &
        \multicolumn{5}{c@{}}{%
            \textbf{Clean BG w/ Distractor}%
        } \\

        \cmidrule(lr){3-7}

        & &
        \TIIcenter{\textbf{Irregular}} &
        \TIIcenter{\textbf{Elongated}} &
        \TIIcenter{\textbf{Bulky}} &
        \TIIcenter{\textbf{Upright}} &
        \TIIcenter{$\boldsymbol{\overline{SR}}$} \\

        \midrule

        \textbf{LingBot-VLA 2.0}~\cite{lingbotvla2} &
        76.5 & 60.0 & 67.0 & 64.5 & 68.5 & 65.0 \\

        \mbox{%
            \textbf{LingBot-VLA 2.0}~\cite{lingbotvla2}
            \textbf{+ COPC}%
        } &
        \TIIhigh{82.5} &
        \TIIhigh{67.0} &
        \TIIlow{71.0} &
        \TIIhigh{71.5} &
        \TIIhigh{74.5} &
        \TIIhigh{71.0} \\

        \midrule

        $\boldsymbol{\pi}_{\mathbf{0.5}}$~\cite{pmlr-v305-black25a} &
        66.5 & 60.0 & 62.5 & 64.0 & 64.5 & 62.8 \\

        \mbox{%
            $\boldsymbol{\pi}_{\mathbf{0.5}}$~\cite{pmlr-v305-black25a}
            \textbf{+ COPC}%
        } &
        \TIIhigh{72.0} &
        \TIIhigh{67.5} &
        \TIIlow{63.0} &
        \TIIlow{66.0} &
        \TIIlow{65.5} &
        \TIIlow{65.5} \\

        \midrule

        \textbf{WSA}~\cite{Jiang2026WSA} &
        88.5 & 80.0 & 78.5 & 84.5 & 80.0 & 80.8 \\

        \mbox{%
            \textbf{WSA}~\cite{Jiang2026WSA}
            \textbf{+ COPC}%
        } &
        \TIIlow{88.7} &
        \TIIhigh{88.0} &
        \TIIhigh{85.0} &
        \TIIlow{83.5} &
        \TIIlow{83.5} &
        \TIIlow{85.0} \\

        \midrule

        \textbf{LingBot-VA}~\cite{LiL-RSS-26} &
        76.5 & 75.0 & 72.5 & 74.5 & 71.0 & 73.3 \\

        \mbox{%
            \textbf{LingBot-VA}~\cite{LiL-RSS-26}
            \textbf{+ COPC}%
        } &
        \TIIhigh{85.0} &
        \TIIhigh{84.0} &
        \TIIlow{76.5} &
        \TIIlow{77.5} &
        \TIIhigh{77.5} &
        \TIIhigh{78.9} \\

        \bottomrule

    \end{tabularx}
    \endgroup
\end{table*}

\begin{table*}[t]
    \centering
    \caption{Investigation of impact of affordance-rich distractor in random background. RFMs with and without COPC are compared under single-distractor settings. $\overline{\mathrm{SR}}$ denotes the average success rate across the four distractor groups.}
    \label{tab:random_clutter_results}

    \begingroup

    \fontsize{7.5}{8.5}\selectfont
    \renewcommand{\arraystretch}{0.98}
    \setlength{\extrarowheight}{0pt}

    \setlength{\tabcolsep}{0.5pt}
    \setlength{\fboxsep}{0pt}

    \setlength{\arrayrulewidth}{0.3pt}
    \setlength{\heavyrulewidth}{0.9pt}
    \setlength{\lightrulewidth}{0.4pt}
    \setlength{\cmidrulewidth}{0.3pt}
    \setlength{\aboverulesep}{1.0pt}
    \setlength{\belowrulesep}{1.0pt}
    \arrayrulecolor{black}

    \definecolor{TIVstrong}{HTML}{F7CBA2}
    \definecolor{TIVlight}{HTML}{FDE9CF}

    \def\TIVhigh#1{%
        \colorbox{TIVstrong}{%
            \makebox[\linewidth][c]{\strut\textbf{#1}}%
        }%
    }

    \def\TIVlow#1{%
        \colorbox{TIVlight}{%
            \makebox[\linewidth][c]{\strut\textbf{#1}}%
        }%
    }

    \def\TIVgap{%
        {\color{white}\vrule width 0.3pt}%
    }

    \def\TIVhead#1{%
        \multirow[c]{2}{=}[-1.15pt]{%
            \centering #1%
        }%
    }

    \def\TIVcenter#1{%
        \makebox[\linewidth][c]{#1}%
    }

    \begin{tabularx}{\textwidth}{
        @{}
        >{\raggedright\arraybackslash}p{4.25cm}
        |
        >{\centering\arraybackslash}p{2.50cm}
        |
        >{\centering\arraybackslash}X
        !{\TIVgap}
        >{\centering\arraybackslash}X
        !{\TIVgap}
        >{\centering\arraybackslash}X
        !{\TIVgap}
        >{\centering\arraybackslash}X
        |
        >{\centering\arraybackslash}p{1.60cm}
        @{}
    }

        \toprule

        \TIVhead{\TIVcenter{\textbf{Model}}} &
        \TIVhead{%
            \TIVcenter{%
                \begin{tabular}[c]{@{}c@{}}
                    \textbf{Random BG}\\
                    \textbf{w/o Distractor}
                \end{tabular}%
            }%
        } &
        \multicolumn{5}{c@{}}{%
            \textbf{Random BG w/ Distractor}%
        } \\

        \cmidrule(lr){3-7}

        & &
        \TIVcenter{\textbf{Irregular}} &
        \TIVcenter{\textbf{Elongated}} &
        \TIVcenter{\textbf{Bulky}} &
        \TIVcenter{\textbf{Upright}} &
        \TIVcenter{$\boldsymbol{\overline{SR}}$} \\

        \midrule

        \textbf{LingBot-VLA 2.0}~\cite{lingbotvla2} &
        44.5 & 31.5 & 31.5 & 37.0 & 36.0 & 34.0 \\

        \mbox{%
            \textbf{LingBot-VLA 2.0}~\cite{lingbotvla2}
            \textbf{+ COPC}%
        } &
        \TIVhigh{51.0} &
        \TIVhigh{40.0} &
        \TIVhigh{39.5} &
        \TIVhigh{43.5} &
        \TIVlow{40.0} &
        \TIVhigh{40.8} \\

        \midrule

        $\boldsymbol{\pi}_{\mathbf{0.5}}$~\cite{pmlr-v305-black25a} &
        25.5 & 28.5 & 27.0 & 27.5 & 32.5 & 28.9 \\

        \mbox{%
            $\boldsymbol{\pi}_{\mathbf{0.5}}$~\cite{pmlr-v305-black25a}
            \textbf{+ COPC}%
        } &
        \TIVhigh{37.0} &
        \TIVhigh{38.0} &
        \TIVhigh{38.5} &
        \TIVhigh{37.0} &
        \TIVhigh{39.0} &
        \TIVhigh{38.1} \\

        \midrule

        \textbf{WSA}~\cite{Jiang2026WSA} &
        73.5 & 69.5 & 70.0 & 71.5 & 70.0 & 70.3 \\

        \mbox{%
            \textbf{WSA}~\cite{Jiang2026WSA}
            \textbf{+ COPC}%
        } &
        \TIVlow{78.0} &
        \TIVhigh{76.5} &
        \TIVhigh{76.0} &
        \TIVhigh{79.5} &
        \TIVhigh{79.0} &
        \TIVhigh{77.8} \\

        \midrule

        \textbf{LingBot-VA}~\cite{LiL-RSS-26} &
        32.0 & 26.0 & 24.5 & 23.0 & 25.0 & 24.6 \\

        \mbox{%
            \textbf{LingBot-VA}~\cite{LiL-RSS-26}
            \textbf{+ COPC}%
        } &
        \TIVhigh{37.5} &
        \TIVhigh{32.5} &
        \TIVhigh{33.5} &
        \TIVhigh{33.5} &
        \TIVhigh{36.9} &
        \TIVhigh{34.1} \\

        \bottomrule

    \end{tabularx}
    \endgroup
\end{table*}

\begin{table}[t]
    \centering
    \caption{Investigation of Distraction Risk Level. Each model is tested under High, Medium, and Low mixed-risk settings.}
    \label{tab:mixed_risk_results}

    \begingroup

    \fontsize{8}{9.2}\selectfont
    \renewcommand{\arraystretch}{1.00}
    \setlength{\extrarowheight}{0pt}

    \setlength{\tabcolsep}{0.5pt}
    \setlength{\fboxsep}{0pt}

    \setlength{\arrayrulewidth}{0.3pt}
    \setlength{\heavyrulewidth}{0.9pt}
    \setlength{\lightrulewidth}{0.4pt}
    \setlength{\aboverulesep}{1.3pt}
    \setlength{\belowrulesep}{1.3pt}
    \arrayrulecolor{black}

    \definecolor{TMIXstrong}{HTML}{F7CBA2}
    \definecolor{TMIXlight}{HTML}{FDE9CF}

    \def\TMIXhigh#1{%
        \colorbox{TMIXstrong}{%
            \makebox[\linewidth][c]{\strut\textbf{#1}}%
        }%
    }

    \def\TMIXlow#1{%
        \colorbox{TMIXlight}{%
            \makebox[\linewidth][c]{\strut\textbf{#1}}%
        }%
    }

    \def\TMIXgap{%
        {\color{white}\vrule width 0.3pt}%
    }

    \def\TMIXhead#1{%
        \makebox[\linewidth][c]{\strut#1}%
    }

    \begin{tabularx}{\columnwidth}{
        @{}l
        |
        >{\centering\arraybackslash}X
        !{\TMIXgap}
        >{\centering\arraybackslash}X
        !{\TMIXgap}
        >{\centering\arraybackslash}X
        |
        >{\centering\arraybackslash}X
        @{}
    }

        \toprule

        \multicolumn{1}{@{}c|}{%
            \strut\textbf{Model}%
        } &
        \TMIXhead{\textbf{High}} &
        \TMIXhead{\textbf{Med.}} &
        \TMIXhead{\textbf{Low}} &
        \TMIXhead{$\boldsymbol{\overline{SR}}$} \\

        \midrule

        \textbf{LingBot-VLA 2.0}~\cite{lingbotvla2} &
        59.5 & 59.0 & 64.0 & 60.8 \\

        \mbox{%
            \textbf{LingBot-VLA 2.0}~\cite{lingbotvla2}
            \textbf{+ COPC}%
        } &
        \TMIXhigh{66.0} &
        \TMIXhigh{66.5} &
        \TMIXlow{65.0} &
        \TMIXlow{65.8} \\

        \midrule

        $\boldsymbol{\pi}_{\mathbf{0.5}}$~\cite{pmlr-v305-black25a} &
        52.0 & 55.0 & 51.5 & 52.8 \\

        \mbox{%
            $\boldsymbol{\pi}_{\mathbf{0.5}}$~\cite{pmlr-v305-black25a}
            \textbf{+ COPC}%
        } &
        \TMIXhigh{62.0} &
        \TMIXhigh{62.5} &
        \TMIXhigh{63.0} &
        \TMIXhigh{62.5} \\

        \midrule

        \textbf{WSA}~\cite{Jiang2026WSA} &
        78.0 & 76.5 & 78.5 & 77.7 \\

        \mbox{%
            \textbf{WSA}~\cite{Jiang2026WSA}
            \textbf{+ COPC}%
        } &
        \TMIXlow{80.0} &
        \TMIXhigh{83.0} &
        \TMIXlow{83.0} &
        \TMIXlow{82.0} \\

        \midrule

        \textbf{LingBot-VA}~\cite{LiL-RSS-26} &
        65.6 & 62.8 & 64.4 & 64.3 \\

        \mbox{%
            \textbf{LingBot-VA}~\cite{LiL-RSS-26}
            \textbf{+ COPC}%
        } &
        \TMIXlow{68.8} &
        \TMIXhigh{71.2} &
        \TMIXlow{64.4} &
        \TMIXlow{68.1} \\

        \bottomrule

    \end{tabularx}
    \endgroup
\end{table}

\begin{table*}[t]
    \centering
    \caption{Investigation of distractor quantity across three risk levels.}
    \label{tab:quantity_results}

    \begingroup

    \fontsize{7.5}{8.5}\selectfont
    \renewcommand{\arraystretch}{0.98}
    \setlength{\extrarowheight}{0pt}
    \setlength{\tabcolsep}{0.5pt}
    \setlength{\fboxsep}{0pt}

    \setlength{\arrayrulewidth}{0.3pt}
    \setlength{\heavyrulewidth}{0.9pt}
    \setlength{\lightrulewidth}{0.4pt}
    \setlength{\cmidrulewidth}{0.3pt}
    \setlength{\aboverulesep}{1.0pt}
    \setlength{\belowrulesep}{1.0pt}
    \arrayrulecolor{black}

    \definecolor{TIIIstrong}{HTML}{F7CBA2}
    \definecolor{TIIIlight}{HTML}{FDE9CF}

    \def\TIIIhigh#1{%
        \colorbox{TIIIstrong}{%
            \makebox[\linewidth][c]{\strut\textbf{#1}}%
        }%
    }
    \def\TIIIlow#1{%
        \colorbox{TIIIlight}{%
            \makebox[\linewidth][c]{\strut\textbf{#1}}%
        }%
    }
    \def\TIIIgap{{\color{white}\vrule width 0.3pt}}
    \def\TIIIhead#1{%
        \multirow[c]{2}{=}[-1.15pt]{\centering #1}%
    }
    \def\TIIIcenter#1{\makebox[\linewidth][c]{#1}}

    \begin{tabularx}{\textwidth}{
        @{}
        >{\raggedright\arraybackslash}p{4.25cm}
        |
        >{\centering\arraybackslash}X
        !{\TIIIgap}
        >{\centering\arraybackslash}X
        !{\TIIIgap}
        >{\centering\arraybackslash}X
        |
        >{\centering\arraybackslash}X
        !{\TIIIgap}
        >{\centering\arraybackslash}X
        !{\TIIIgap}
        >{\centering\arraybackslash}X
        |
        >{\centering\arraybackslash}X
        !{\TIIIgap}
        >{\centering\arraybackslash}X
        !{\TIIIgap}
        >{\centering\arraybackslash}X
        |
        >{\centering\arraybackslash}p{1.30cm}
        @{}
    }
        \toprule

        \TIIIhead{\TIIIcenter{\textbf{Model}}} &
        \multicolumn{3}{c|}{\textbf{High}} &
        \multicolumn{3}{c|}{\textbf{Medium}} &
        \multicolumn{3}{c|}{\textbf{Low}} &
        \TIIIhead{\TIIIcenter{$\boldsymbol{\overline{SR}}$}} \\

        \cmidrule(lr){2-4}
        \cmidrule(lr){5-7}
        \cmidrule(lr){8-10}

        &
        \TIIIcenter{\textbf{N1}} &
        \TIIIcenter{\textbf{N2}} &
        \TIIIcenter{\textbf{N3}} &
        \TIIIcenter{\textbf{N1}} &
        \TIIIcenter{\textbf{N2}} &
        \TIIIcenter{\textbf{N3}} &
        \TIIIcenter{\textbf{N1}} &
        \TIIIcenter{\textbf{N2}} &
        \TIIIcenter{\textbf{N3}} & \\

        \midrule

        \textbf{LingBot-VLA 2.0}~\cite{lingbotvla2} &
        63.5 & 59.5 & 45.5 &
        65.0 & 59.0 & 51.5 &
        65.5 & 64.0 & 51.5 & 58.3 \\

        \mbox{\textbf{LingBot-VLA 2.0}~\cite{lingbotvla2}
              \textbf{+ COPC}} &
        \TIIIhigh{70.5} &
        \TIIIhigh{66.0} &
        \TIIIlow{50.0} &
        \TIIIlow{69.0} &
        \TIIIhigh{66.5} &
        \TIIIhigh{57.0} &
        \TIIIhigh{74.5} &
        \TIIIlow{65.0} &
        \TIIIhigh{60.0} &
        \TIIIhigh{64.3} \\

        \midrule

        $\boldsymbol{\pi}_{\mathbf{0.5}}$~\cite{pmlr-v305-black25a} &
        59.5 & 52.0 & 45.0 &
        62.5 & 55.0 & 49.0 &
        61.5 & 51.5 & 51.0 & 54.1 \\

        \mbox{$\boldsymbol{\pi}_{\mathbf{0.5}}$~\cite{pmlr-v305-black25a}
              \textbf{+ COPC}} &
        \TIIIhigh{66.0} &
        \TIIIhigh{62.0} &
        \TIIIhigh{55.0} &
        \TIIIlow{66.0} &
        \TIIIhigh{62.5} &
        \TIIIhigh{61.5} &
        \TIIIhigh{68.5} &
        \TIIIhigh{63.0} &
        \TIIIlow{56.0} &
        \TIIIhigh{62.3} \\

        \midrule

        \textbf{WSA}~\cite{Jiang2026WSA} &
        77.0 & 78.0 & 75.0 &
        81.0 & 76.5 & 76.0 &
        81.5 & 78.5 & 78.0 & 77.9 \\

        \mbox{\textbf{WSA}~\cite{Jiang2026WSA}
              \textbf{+ COPC}} &
        \TIIIhigh{88.0} &
        \TIIIlow{80.0} &
        \TIIIlow{79.5} &
        \TIIIlow{85.0} &
        \TIIIhigh{83.0} &
        \TIIIlow{79.5} &
        \TIIIlow{86.5} &
        \TIIIlow{83.0} &
        \TIIIlow{82.5} &
        \TIIIhigh{83.0} \\

        \midrule

        \textbf{LingBot-VA}~\cite{LiL-RSS-26} &
        71.0 & 65.6 & 61.5 &
        73.5 & 62.8 & 62.5 &
        71.5 & 64.4 & 60.5 & 65.9 \\

        \mbox{\textbf{LingBot-VA}~\cite{LiL-RSS-26}
              \textbf{+ COPC}} &
        \TIIIhigh{80.5} &
        \TIIIlow{68.8} &
        \TIIIhigh{68.5} &
        \TIIIlow{77.5} &
        \TIIIhigh{71.2} &
        \TIIIhigh{68.5} &
        \TIIIhigh{80.5} &
        \TIIIlow{64.4} &
        \TIIIlow{64.0} &
        \TIIIhigh{71.5} \\

        \bottomrule
    \end{tabularx}
    \endgroup
\end{table*}

\begin{table}[t]
    \centering
    \caption{Component-wise Ablation Study under Clean+Irregular. VLA denotes LingBot-VLA 2.0. Parentheses indicate SR drops from that of Full COPC.}
    \label{tab:copc_ablation}

    \begingroup

    \fontsize{8}{9.2}\selectfont
    \renewcommand{\arraystretch}{1.08}
    \setlength{\extrarowheight}{0pt}
    \setlength{\tabcolsep}{0.5pt}

    \setlength{\arrayrulewidth}{0.3pt}
    \setlength{\heavyrulewidth}{0.9pt}
    \setlength{\lightrulewidth}{0.4pt}
    \setlength{\aboverulesep}{1.3pt}
    \setlength{\belowrulesep}{1.3pt}
    \arrayrulecolor{black}

    \definecolor{AblGreen}{HTML}{27845A}
    \definecolor{AblRed}{HTML}{CC4B4B}
    \definecolor{AblGray}{HTML}{888888}

    \def\AblYes{%
        \textcolor{AblGreen}{$\checkmark$}%
    }

    \def\AblNo{%
        \textcolor{AblRed}{$\times$}%
    }

    \def\AblNA{%
        \textcolor{AblGray}{--}%
    }

    \def\AblHead#1#2{%
        {\fontsize{7.5}{8.5}\selectfont
         \shortstack[c]{\textbf{#1}\\\textbf{#2}}}%
    }

    \def\AblResult#1#2{%
        \mbox{%
            #1\kern0.5pt
            {\fontsize{6.5}{7.5}\selectfont
             ($\downarrow$#2)}%
        }%
    }

    \renewcommand{\tabularxcolumn}[1]{m{#1}}

    \begin{tabularx}{\columnwidth}{
        @{}
        >{\raggedright\arraybackslash}m{1.80cm}
        |
        >{\centering\arraybackslash}m{1.22cm}
        >{\centering\arraybackslash}m{1.09cm}
        >{\centering\arraybackslash}m{1.47cm}
        |
        >{\centering\arraybackslash}X
        |
        >{\centering\arraybackslash}X
        @{}
    }

        \toprule

        \makebox[\linewidth][c]{\textbf{Variant}} &
        \AblHead{Region}{Protection} &
        \AblHead{Head}{Selection} &
        \AblHead{Soft}{Reweighting} &
        \textbf{VLA}~\cite{lingbotvla2} &
        \textbf{WSA}~\cite{Jiang2026WSA} \\

        \midrule

        \textbf{w/o COPC} &
        \AblNA &
        \AblNA &
        \AblNA &
        60.0 &
        80.0 \\

        \textbf{Full COPC} &
        \AblYes &
        \AblYes &
        \AblYes &
        \textbf{67.0} &
        \textbf{88.0} \\

        \midrule

        \textbf{w/o Protection} &
        \AblNo &
        \AblYes &
        \AblYes &
        \AblResult{64.0}{3.0} &
        \AblResult{85.5}{2.5} \\

        \textbf{All Heads} &
        \AblYes &
        \AblNo &
        \AblYes &
        \AblResult{65.5}{1.5} &
        \AblResult{80.5}{7.5} \\

        \textbf{Hard Zeroing} &
        \AblYes &
        \AblYes &
        \AblNo &
        \AblResult{53.5}{13.5} &
        \AblResult{68.0}{20.0} \\

        \bottomrule

    \end{tabularx}
    \endgroup
\end{table}

\begingroup

\def\RealTableSetup{%
    \fontsize{7.5}{8.5}\selectfont
    \renewcommand{\arraystretch}{0.98}%
    \setlength{\extrarowheight}{0pt}%
    \setlength{\tabcolsep}{0.5pt}%
    \setlength{\fboxsep}{0pt}%
    \setlength{\arrayrulewidth}{0.3pt}%
    \setlength{\heavyrulewidth}{0.9pt}%
    \setlength{\lightrulewidth}{0.4pt}%
    \setlength{\cmidrulewidth}{0.3pt}%
    \setlength{\aboverulesep}{1.0pt}%
    \setlength{\belowrulesep}{1.0pt}%
    \arrayrulecolor{black}%
    \definecolor{RealHighlight}{HTML}{F7CBA2}%
}

\def\RealCenter#1{\makebox[\linewidth][c]{#1}}

\def\RealTaskHead#1{%
    \multirow[c]{3}{=}[-2.30pt]{%
        \centering\textbf{#1}%
    }%
}

\def\RealCOPC#1{%
    \colorbox{RealHighlight}{%
        \makebox[\linewidth][c]{\strut\textbf{#1}}%
    }%
}

\def\RealBlackRow{%
    \arrayrulecolor{black}%
    \specialrule{0.4pt}{0.3pt}{0.3pt}%
}

\def\RealWhiteRow{%
    \arrayrulecolor{white}%
    \specialrule{0.4pt}{0.3pt}{0.3pt}%
    \arrayrulecolor{black}%
}

\def\RealBottomRow{%
    \arrayrulecolor{black}%
    \specialrule{0.9pt}{0.3pt}{0pt}%
}

\begin{table*}[t]
    \centering
    \caption{Success rates (\%) in the Chemistry Lab under
    Clean BG and novel lighting conditions. WSA is the baseline,
    and +COPC denotes WSA equipped with COPC. Conditions without
    distractors are evaluated only for the baseline.}
    \label{tab:chemistry_lab_results}

    \begingroup
    \RealTableSetup

    \begin{tabularx}{\textwidth}{
        @{}
        >{\raggedright\arraybackslash}p{4.80cm}
        |
        >{\centering\arraybackslash}X
        *{5}{|>{\centering\arraybackslash}X}
        @{}
    }
        \toprule

        \RealTaskHead{Chemistry Lab} &
        \multicolumn{3}{c|}{\textbf{Clean Background}} &
        \multicolumn{3}{c@{}}{\textbf{Random Background}} \\

        \cmidrule(lr){2-4}
        \cmidrule(lr){5-7}

        &
        \RealCenter{\textbf{w/o Distractor}} &
        \multicolumn{2}{c|}{\textbf{w/ Distractor}} &
        \RealCenter{\textbf{w/o Distractor}} &
        \multicolumn{2}{c@{}}{\textbf{w/ Distractor}} \\

        \cmidrule(lr){2-2}
        \cmidrule(lr){3-4}
        \cmidrule(lr){5-5}
        \cmidrule(lr){6-7}

        &
        \textbf{WSA}~\cite{Jiang2026WSA} &
        \textbf{WSA}~\cite{Jiang2026WSA} &
        \textbf{+ COPC} &
        \textbf{WSA}~\cite{Jiang2026WSA} &
        \textbf{WSA}~\cite{Jiang2026WSA} &
        \textbf{+ COPC} \\

        \RealBlackRow

        Extinguish alcohol lamp &
        50.0 & 41.7 & \RealCOPC{58.3} &
        41.7 & 33.3 & \RealCOPC{50.0} \\

        \RealWhiteRow

        Disconnect rubber tube connector &
        100.0 & 50.0 & \RealCOPC{66.7} &
        75.0 & 50.0 & \RealCOPC{66.7} \\

        \RealWhiteRow

        Pick up and uncap test tube &
        75.0 & 75.0 & \RealCOPC{91.7} &
        66.7 & 58.3 & \RealCOPC{83.3} \\

        \RealWhiteRow

        Empty collection bottle into basin &
        75.0 & 66.7 & \RealCOPC{91.7} &
        66.7 & 66.7 & \RealCOPC{83.3} \\

        \RealWhiteRow

        Place tube cap in white container &
        91.7 & 50.0 & \RealCOPC{66.7} &
        83.3 & 33.3 & \RealCOPC{58.3} \\

        \RealBlackRow

        \RealCenter{$\boldsymbol{\overline{SR}}$} &
        78.3 & 56.7 & \RealCOPC{75.0} &
        66.7 & 48.3 & \RealCOPC{68.3} \\

        \RealBottomRow
    \end{tabularx}
    \endgroup
\end{table*}

\begin{table*}[t]
    \centering
    \caption{Success rates (\%) in Fruit Sorting under Clean BG
    and novel tablecloth conditions. WSA is the baseline, and
    +COPC denotes WSA equipped with COPC. Conditions without
    distractors are evaluated only for the baseline.}
    \label{tab:fruit_sorting_results}

    \begingroup
    \RealTableSetup

    \begin{tabularx}{\textwidth}{
        @{}
        >{\raggedright\arraybackslash}p{5.60cm}
        |
        >{\centering\arraybackslash}X
        *{5}{|>{\centering\arraybackslash}X}
        @{}
    }
        \toprule

        \RealTaskHead{Fruit Sorting} &
        \multicolumn{3}{c|}{\textbf{Clean Background}} &
        \multicolumn{3}{c@{}}{\textbf{Random Background}} \\

        \cmidrule(lr){2-4}
        \cmidrule(lr){5-7}

        &
        \RealCenter{\textbf{w/o Distractor}} &
        \multicolumn{2}{c|}{\textbf{w/ Distractor}} &
        \RealCenter{\textbf{w/o Distractor}} &
        \multicolumn{2}{c@{}}{\textbf{w/ Distractor}} \\

        \cmidrule(lr){2-2}
        \cmidrule(lr){3-4}
        \cmidrule(lr){5-5}
        \cmidrule(lr){6-7}

        &
        \textbf{WSA}~\cite{Jiang2026WSA} &
        \textbf{WSA}~\cite{Jiang2026WSA} &
        \textbf{+ COPC} &
        \textbf{WSA}~\cite{Jiang2026WSA} &
        \textbf{WSA}~\cite{Jiang2026WSA} &
        \textbf{+ COPC} \\

        \RealBlackRow

        Place banana in transparent container &
        91.7 & 83.3 & \RealCOPC{100.0} &
        83.3 & 83.3 & \RealCOPC{100.0} \\

        \RealWhiteRow

        Add dark purple grapes to container with banana &
        83.3 & 75.0 & \RealCOPC{100.0} &
        83.3 & 66.7 & \RealCOPC{91.7} \\

        \RealWhiteRow

        Place dark red grapes in empty pink bowl &
        83.3 & 58.3 & \RealCOPC{66.7} &
        75.0 & 50.0 & \RealCOPC{66.7} \\

        \RealBlackRow

        \RealCenter{$\boldsymbol{\overline{SR}}$} &
        86.1 & 72.2 & \RealCOPC{88.9} &
        80.5 & 66.7 & \RealCOPC{86.1} \\

        \RealBottomRow
    \end{tabularx}
    \endgroup
\end{table*}

\begin{table*}[t]
    \centering
    \caption{Success rates (\%) in Writing Desk under Clean BG
    and novel tablecloth conditions. WSA is the baseline, and
    +COPC denotes WSA equipped with COPC. Conditions without
    distractors are evaluated only for the baseline.}
    \label{tab:writing_desk_results}

    \begingroup
    \RealTableSetup

    \begin{tabularx}{\textwidth}{
        @{}
        >{\raggedright\arraybackslash}p{4.70cm}
        |
        >{\centering\arraybackslash}X
        *{5}{|>{\centering\arraybackslash}X}
        @{}
    }
        \toprule

        \RealTaskHead{Writing Desk} &
        \multicolumn{3}{c|}{\textbf{Clean Background}} &
        \multicolumn{3}{c@{}}{\textbf{Random Background}} \\

        \cmidrule(lr){2-4}
        \cmidrule(lr){5-7}

        &
        \RealCenter{\textbf{w/o Distractor}} &
        \multicolumn{2}{c|}{\textbf{w/ Distractor}} &
        \RealCenter{\textbf{w/o Distractor}} &
        \multicolumn{2}{c@{}}{\textbf{w/ Distractor}} \\

        \cmidrule(lr){2-2}
        \cmidrule(lr){3-4}
        \cmidrule(lr){5-5}
        \cmidrule(lr){6-7}

        &
        \textbf{WSA}~\cite{Jiang2026WSA} &
        \textbf{WSA}~\cite{Jiang2026WSA} &
        \textbf{+ COPC} &
        \textbf{WSA}~\cite{Jiang2026WSA} &
        \textbf{WSA}~\cite{Jiang2026WSA} &
        \textbf{+ COPC} \\

        \RealBlackRow

        Pick up and hand over paper &
        75.0 & 75.0 & \RealCOPC{91.7} &
        66.7 & 66.7 & \RealCOPC{83.3} \\

        \RealWhiteRow

        Place red marker in pen holder &
        58.3 & 58.3 & \RealCOPC{75.0} &
        50.0 & 41.7 & \RealCOPC{75.0} \\

        \RealWhiteRow

        Place red and white erasers in box &
        66.7 & 58.3 & \RealCOPC{83.3} &
        58.3 & 58.3 & \RealCOPC{75.0} \\

        \RealBlackRow

        \RealCenter{$\boldsymbol{\overline{SR}}$} &
        66.7 & 63.9 & \RealCOPC{83.3} &
        58.3 & 55.6 & \RealCOPC{77.8} \\

        \RealBottomRow
    \end{tabularx}
    \endgroup
\end{table*}

\begin{figure}[t]
    \centering

    \begin{subfigure}[t]{0.95\linewidth}
        \centering
        \includegraphics[width=\linewidth]{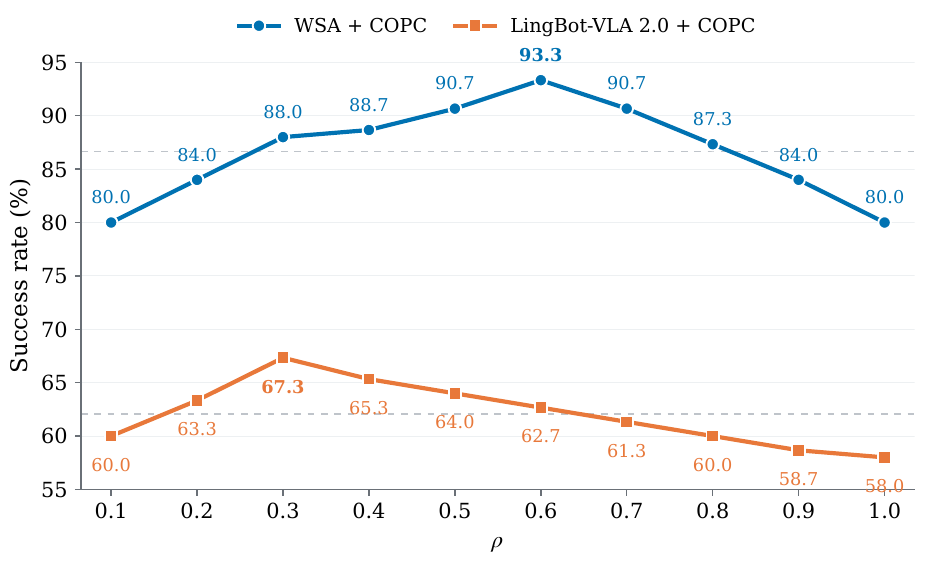}
        \caption{}
        \label{fig:hyperparameter-rho}
    \end{subfigure}

    \begin{subfigure}[t]{0.95\linewidth}
        \centering
        \includegraphics[width=\linewidth]{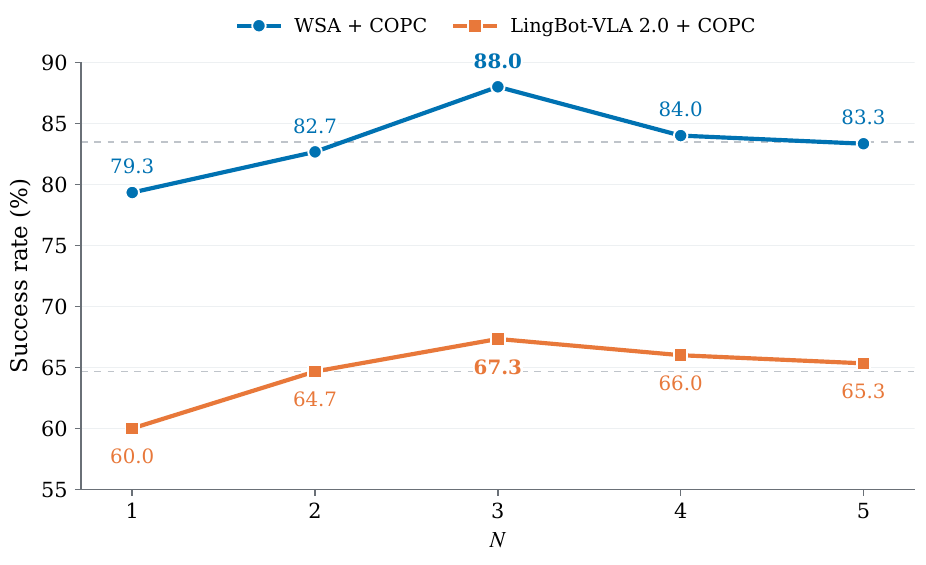}
        \caption{}
        \label{fig:hyperparameter-N}
    \end{subfigure}

    \caption{Hyperparameter sensitivity of COPC under
    Clean+Irregular.
    (a) Effect of the candidate selection ratio $\rho$.
    (b) Effect of the number of auxiliary prompts $N$.}
    \label{fig:hyperparameter}
\end{figure}

\begin{figure*}[t]
    \centering

    \begin{minipage}{\textwidth}
        \centering

        \begin{subfigure}[t]{\linewidth}
            \centering
            \includegraphics[width=\linewidth]{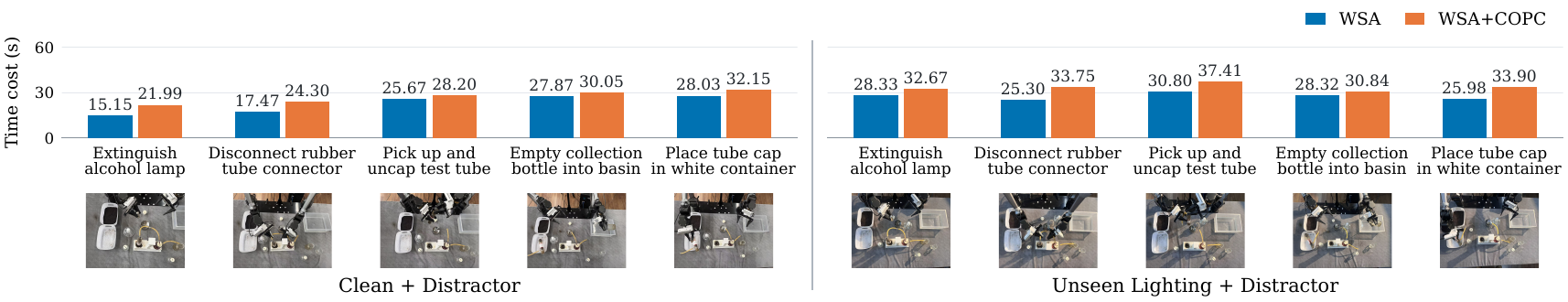}
            \caption{Chemistry Lab.}
            \label{fig:chemistry_lab_time}
        \end{subfigure}

        \par\vspace{0.3em}

        \begin{subfigure}[t]{0.4875\linewidth}
            \centering
            \includegraphics[width=\linewidth]{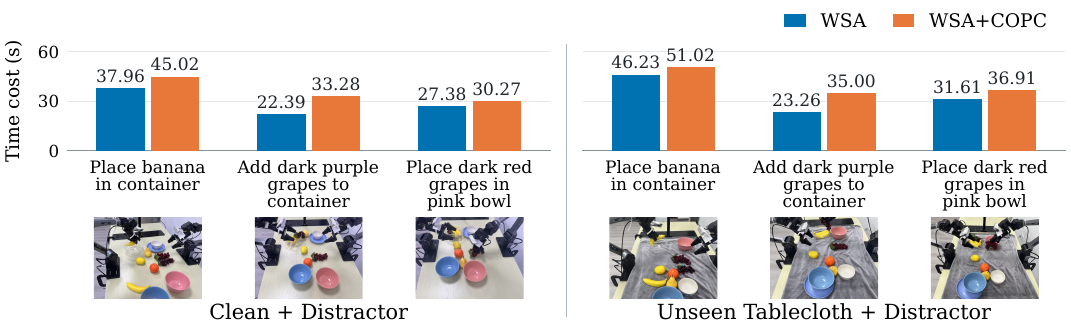}
            \caption{Fruit Sorting.}
            \label{fig:fruit_sorting_time}
        \end{subfigure}%
        \hfill

        \begin{subfigure}[t]{0.4875\linewidth}
            \centering
            \includegraphics[width=\linewidth]{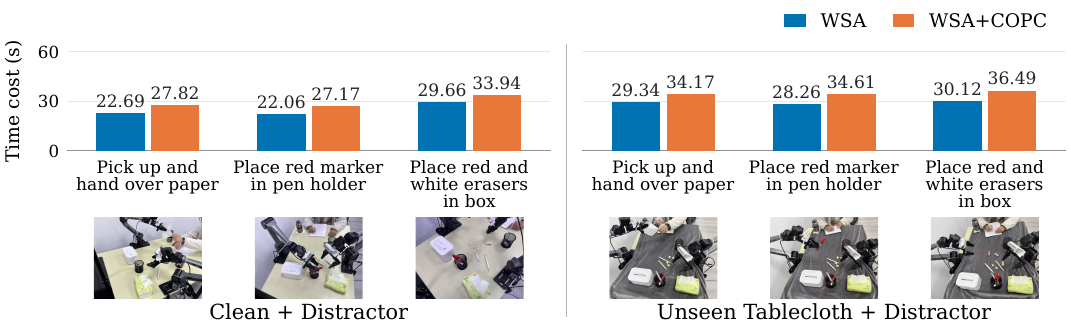}
            \caption{Writing Desk.}
            \label{fig:desktop_time}
        \end{subfigure}
    \end{minipage}

    \caption{
        Real-world experimental scenarios and time costs
        of WSA and WSA+COPC under standard and unseen
        visual conditions.
    }
    \label{fig:real_world_time}
\end{figure*}

In this section, we conduct comprehensive experiments to answer the following research questions:

\begin{tcolorbox}[
    colback=white,
    colframe=black!60,
    boxrule=0.5pt,
    arc=0pt,
    left=6pt,
    right=6pt,
    top=4pt,
    bottom=4pt,
    boxsep=0pt
]
\noindent
\textbf{Q1:} Does removing object-anchored shortcuts restore instruction-consistent
manipulation, and how does that robustness scale with the affording strength, semantic and scene clutter of the distractor?\\
\textbf{Q2:} Which ingredient of the calibration is responsible for the gain and how sensitive is COPC to the probing prompts and to the strength of suppression?\\
\textbf{Q3:} Does the calibration transfer to a physical robot, where objects are placed freely and perception is no longer clean, without any re-tuning?
\end{tcolorbox}
We first introduce the experimental setup in Section~\ref{subsec:experimental_setup}. The three questions are then addressed in Sections~\ref{subsec:robotwin_evaluation}, \ref{subsec:ablation_analysis}, and \ref{subsec:real_world_evaluation}, respectively.

\subsection{Experimental Setup}
\label{subsec:experimental_setup}

\noindent\textbf{Benchmark and Baselines.} We evaluate on RoboTwin 2.0~\cite{pmlr-v306-chen26j}, a simulated benchmark of 50 bimanual manipulation tasks. To examine both the effectiveness and the broad-applicability of COPC, we consider four representative RFMs: LingBot-VLA 2.0~\cite{lingbotvla2}, $\pi_{0.5}$~\cite{pmlr-v305-black25a}, LingBot-VA~\cite{LiL-RSS-26}, and WSA~\cite{Jiang2026WSA}. All four are initialized from publicly available checkpoints post-trained on the official Clean demonstrations of RoboTwin 2.0.

\noindent\textbf{Testing Scenario and Evaluation Protocol.} We construct paired Clean and Bias scenes to examine the impact of task-irrelevant visual distractors on robotic manipulation. Within each pair, the task, initial robot state, and all other conditions are kept identical, except for the additional distractors in the Bias scene. Under this controlled setting, task success rate (SR) is used to measure manipulation performance. For each policy, we compare SR with and without COPC under identical conditions to determine whether COPC mitigates distractor-induced performance drops.

\noindent\textbf{Distractor Selection and Categorization.} To identify representative visual distractors, we measure the occurrences of 120 object categories across 2,500 Clean demonstrations from RoboTwin 2.0. Each category is counted only once per episode, regardless of how many times it appears within that episode. A total of 46 categories appear in at least 50 episodes and are retained as candidates. These candidates are further screened against the object-generation and scene-validity constraints of the randomized clutter setting, which leaves 37 eligible categories. To assess their impact on manipulation performance, we compare the success rates of the baseline policy in Clean and Bias scenes across 10 representative tasks. This comparison identifies 24 categories with an average success-rate drop of at least 9 percentage points.  As summarized in Table~\ref{tab:distractor_taxonomy}, we divide the 24 distractors into four groups based on their physical form, with risk levels ranging from L1 (lowest) to L4 (highest). Further details on distractor selection and categorization are provided in Appendix~\ref{app:distractor_selection}.

\subsection{Main Results}
\label{subsec:robotwin_evaluation}

\noindent\textbf{Impact of Single Distractor.}
We first evaluate RFMs under single-object visual distractions from four groups. For each group, we construct Bias scenes by introducing only one distractor from the corresponding group. The results is shown in Table~\ref{tab:clean_clutter_results}, we can draw the following key observations. \textbf{(1)} All baseline policies exhibit performance drops when a single distractor is introduced, indicating that task-irrelevant objects can adversely affect robotic manipulation. \textbf{(2)} COPC achieves positive average gains across all four distractor groups, demonstrating its robustness against visual distractions. \textbf{(3)} Interestingly, COPC also improves manipulation level of RFM in Clean scenes without distractors. This improvement arises because COPC suppresses redundant background cues that remain even without additional distractors, allowing the policy to focus more on task-relevant regions. 

\noindent\textbf{Robustness in Randomized Scenes.}
To analyze the robustness of COPC under background variation, we construct randomized scenes based on the Random setting of RoboTwin 2.0, incorporating environmental variations such as unseen instructions and changes in tabletop height. After that, we place category-specific distractors into the scenes. The results in Table~\ref{tab:random_clutter_results} reveal the following observations: \textbf{(1)} Compared with Clean scenes, the four baseline models exhibit substantial drops in task success rates under the Random setting. This indicates that environmental variations make task completion more challenging and significantly degrade manipulation performance. \textbf{(2)} COPC achieves an average improvement of 8.3 in Random scenes with distractors, compared with 4.6 in Clean scenes, highlighting its effectiveness under combined environmental randomization and visual distractions.

\noindent\textbf{Investigation under Mixed Risk Levels.}
To evaluate the robustness of COPC against co-occurring visual distractors from different categories, we design three mixed-risk settings: High, Medium, and Low. The High setting combines the higher-risk Irregular and Elongated groups, Medium covers all distractor groups, and Low combines the lower-risk Bulky and Upright groups. Each scene contains four distractors to control for variations in distractor quantity. The results shown in Table~\ref{tab:mixed_risk_results} lead to two key observations. \textbf{(1)} Compared with single-distractor settings, baseline RFMs show performance degradation in mixed-risk scenes, reflecting the more complex visual interference from different distractor categories. \textbf{(2)} COPC improves robotic performance across all mixed-risk settings, with a greater overall increase than that in the single-distractor experiments. This stronger improvement stems from COPC's ability to suppress the more diverse task-irrelevant visual cues introduced by multiple distractors.

\noindent\textbf{Impact of Distractor Quantity.}
Building on the preceding mixed-risk settings, we further examine model performance across different scales of visual clutter. For each risk setting, we evaluate three distractor-count levels: N1 (1 distractor), N2 (4 distractors), and N3 (7 distractors). The results shown in Table~\ref{tab:quantity_results} indicate: \textbf{(1)} As the number of distractors increases, baseline policies show a steady decline in performance. This indicates that additional task-irrelevant objects make it harder for the policies to focus on task-relevant visual cues. \textbf{(2)} Moreover, COPC improves performance across the evaluated distractor counts. Notably, WSA maintains relatively high success rates under these conditions, yet COPC still brings an additional boost over this strong baseline. The results demonstrate COPC's ability to enhance already strong policies, rather than benefiting only weaker baselines.

\subsection{Ablation Study}
\label{subsec:ablation_analysis}

\noindent\textbf{Component-wise Analysis.}
We investigate three key components of COPC using LingBot-VLA 2.0 and WSA in the RoboTwin 2.0 Clean+Irregular setting. As shown in Table~\ref{tab:copc_ablation}, the full COPC improves the task success rates of the two models by 7.0 and 8.0 percentage points, respectively. Removing region protection or head selection partially compromises the effectiveness, whereas directly setting the attention weights of salient but task-irrelevant regions to zero results in the largest performance drop. Collectively, the results show that each component contributes to COPC's performance, with soft reweighting playing a particularly important role.

\noindent\textbf{Effect of the Candidate Selection Ratio $\boldsymbol{\rho}$.}
We first investigate the effect of the candidate selection ratio $\rho$. As shown in Fig.~\ref{fig:hyperparameter-rho}, WSA achieves its highest success rate of 93.3 at $\rho=0.6$, whereas LingBot-VLA 2.0 reaches its best result of 67.3 at $\rho=0.3$. As $\rho$ increases, both policies exhibit an initial increase followed by a decline in success rate. This is because an excessively small $\rho$ fails to capture potentially biased regions, whereas an excessively large $\rho$ includes more low-saliency regions in the candidate set, thereby broadening the scope of attention recalibration and reducing its selectivity.

\noindent\textbf{Effect of the Number of Auxiliary Prompts $\boldsymbol{N}$.}
We next examine the effect of the number of auxiliary prompts $N$. As shown in Fig.~\ref{fig:hyperparameter-N}, the success rates of the selected policies increase with $N$ and reach their highest values at $N=3$. However, further increasing the value of $N$ leads to a decline in performance for them. This indicates that an appropriate number of auxiliary prompts provides more comprehensive attention responses. Meanwhile, excessive prompts make the aggregated saliency more diffuse, reducing the discriminability of potentially biased regions.

\subsection{Evaluation on Real-World Tasks}
\label{subsec:real_world_evaluation}
To assess the practical effectiveness of COPC, we conduct experiments on real-world manipulation tasks.

\noindent\textbf{Experimental Setup.}
We use a dual-arm robotic platform consisting of two AgileX PiPER 6-DoF robot arms, each equipped with a two-finger parallel gripper. Visual observations are captured by three Intel RealSense D435-series cameras, including one fixed external camera and two wrist-mounted cameras. As WSA achieves the best overall performance in our preceding simulation experiments, we adopt it as the base policy for real-world evaluation.

\noindent\textbf{Evaluation Protocol.}
For each task, we conduct 12 trials under each experimental setting. In settings with distractors, we introduce 4 to 7 distractor objects into the scene and vary the spatial arrangements across episodes. Success is defined as correctly completing the instructed manipulation and reaching the specified goal state, while sustained execution stalls or incorrect actions that prevent task completion are counted as failures. Based on these criteria, we report success rate to evaluate task completion and time cost to assess execution efficiency, respectively.

\noindent\textbf{Experimental Analysis in Chemistry Lab.}
As shown in Table~\ref{tab:chemistry_lab_results}, We design five manipulation tasks in the Chemistry Lab environment, and conduct experiments under both standard and unseen lighting conditions to evaluate COPC's robustness to visual variations. Both WSA and WSA+COPC exhibit lower average success rates under unseen lighting conditions, indicating that lighting variations affect task performance. Notably, although WSA achieves the best overall performance in our preceding simulation experiments, COPC consistently improves the success rates under standard and unseen lighting conditions, respectively. Furthermore, as shown in Fig.~\ref{fig:chemistry_lab_time}, although COPC incurs additional time costs, these gains demonstrate that COPC improves task reliability at the expense of additional execution time.

\noindent\textbf{Experimental Analysis in Fruit Sorting.}
As shown in Table~\ref{tab:fruit_sorting_results}, introducing COPC enables WSA to achieve success rate at 100 on the first task under both conditions. COPC also improves performance on the most challenging third task. Furthermore, under the unseen-tablecloth condition, the average success rate of WSA with COPC drops by only 2.8 from the standard-tablecloth condition, compared with a 5.5 drop for WSA, indicating better performance retention. The corresponding execution times are reported in Fig.~\ref{fig:fruit_sorting_time}. Although COPC incurs the largest additional time cost on the second task, that task also exhibits the largest improvement in success rate.

\noindent\textbf{Experimental Analysis in Writing Desk.}
Table~\ref{tab:writing_desk_results} summarizes the results under the standard and unseen tablecloth conditions. Compared with WSA, COPC improves the average success rate by 19.4 under the standard tablecloth and 22.2 under the unseen tablecloth. On the second task, WSA's success rate decreases from 58.3 under the standard tablecloth to 41.7 under the unseen tablecloth. In contrast, WSA with COPC achieves 75.0 under both conditions. This suggests that COPC mitigates the impact of background variations on this task. The time-cost results in Fig.~\ref{fig:desktop_time} show that COPC incurs additional execution times of 4.84 s and 5.85 s under the two conditions. Overall, COPC improves task completion reliability with a modest increase in execution time.

\section{Conclusion}
\label{sec:conclusion}

In this work, we investigate object-anchored visual shortcuts in robot foundation models and propose \textbf{COPC}, a training-free attention recalibration framework. COPC identifies potentially biased regions through multi-prompt language-to-visual attention, protects task-relevant regions, and applies mass-preserving reweighting without updating policy parameters. Experiments on RoboTwin 2.0 demonstrate performance improvements under diverse visual distractions, while ablation studies validate the contributions of its key components. Real-world experiments further demonstrate its effectiveness in robotic manipulation. Future work will extend COPC to more robot architectures and complex real-world scenarios.
\FloatBarrier

{
    \small

    \bibliographystyle{ieeenat_fullname}
    \bibliography{main}
}


%

\clearpage

\appendix

\maketitlesupplementary

\begin{figure*}[t]
    \centering
    \includegraphics[width=0.95\textwidth,draft=false]
    {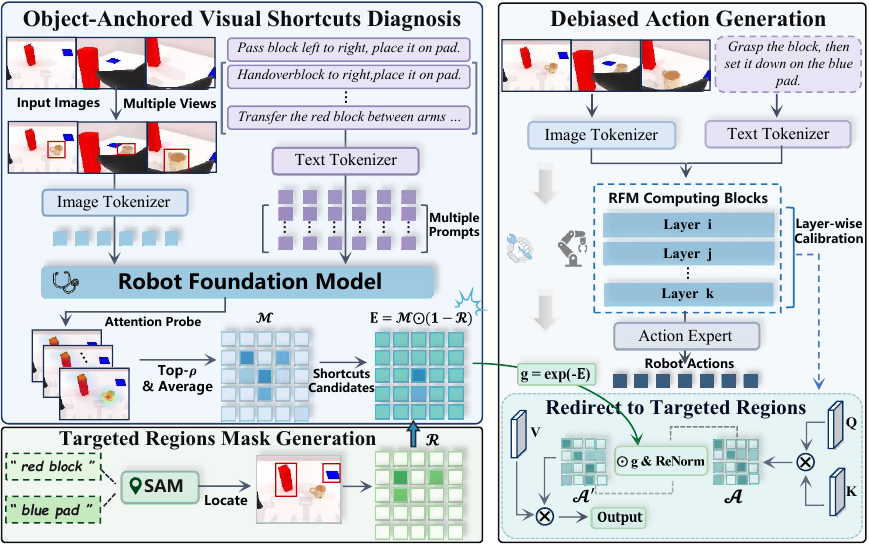}
    \caption{Detailed inference pipeline of COPC. Attention cues from auxiliary prompts and task-conditioned region information jointly guide visual-attention recalibration, after which the policy proceeds with its native action-generation process.}
    \label{fig:copc_framework}
\end{figure*}

\begin{table*}[t]
    \centering
    \caption{The 46 high-frequency object categories appearing in at least 50 episodes among the 2,500 Clean demonstrations in RoboTwin 2.0. Frequency denotes the number of episodes in which each category appears.}
    \label{tab:frequency_candidates}

    \begingroup

    \normalfont
    \small
    \renewcommand{\arraystretch}{0.98}
    \setlength{\extrarowheight}{0pt}

    \setlength{\tabcolsep}{3pt}

    \setlength{\arrayrulewidth}{0.3pt}
    \setlength{\heavyrulewidth}{0.9pt}
    \setlength{\lightrulewidth}{0.4pt}
    \setlength{\cmidrulewidth}{0.3pt}
    \setlength{\aboverulesep}{1.0pt}
    \setlength{\belowrulesep}{1.0pt}
    \arrayrulecolor{black}

    \def\FreqCell#1#2{%
        \begingroup
        \sbox0{\textbf{#1}}%
        \makebox[\linewidth][c]{%
            \makebox[\wd0][l]{#2}%
        }%
        \endgroup
    }

    \def\FreqRow#1#2#3{%
        \FreqCell{ID}{#1} &
        \FreqCell{Object Name}{#2} &
        \FreqCell{Frequency}{#3} \\
    }

    \begin{minipage}[t]{0.48\textwidth}
        \centering

        \begin{tabularx}{\linewidth}{
            @{}
            >{\centering\arraybackslash}p{0.75cm}
            >{\centering\arraybackslash}X
            >{\centering\arraybackslash}p{1.65cm}
            @{}
        }
            \toprule

            \textbf{ID} &
            \textbf{Object Name} &
            \textbf{Frequency} \\

            \midrule

            \FreqRow{001}{Bottle}{250}
            \FreqRow{048}{Stapler}{149}
            \FreqRow{002}{Bowl}{128}
            \FreqRow{075}{Bread}{123}
            \FreqRow{081}{Playing Cards}{111}
            \FreqRow{047}{Mouse}{102}
            \FreqRow{011}{Dustbin}{100}
            \FreqRow{041}{Shoe}{100}
            \FreqRow{060}{Kitchen Pot}{100}
            \FreqRow{071}{Can}{100}
            \FreqRow{110}{Basket}{100}
            \FreqRow{050}{Bell}{82}
            \FreqRow{021}{Cup}{72}
            \FreqRow{077}{Phone}{70}
            \FreqRow{112}{Tea Box}{65}
            \FreqRow{057}{Toy Car}{58}
            \FreqRow{003}{Plate}{50}
            \FreqRow{005}{French Fries}{50}
            \FreqRow{006}{Hamburg}{50}
            \FreqRow{007}{Shoe Box}{50}
            \FreqRow{008}{Tray}{50}
            \FreqRow{015}{Laptop}{50}
            \FreqRow{018}{Microphone}{50}

            \bottomrule
        \end{tabularx}
    \end{minipage}%
    \hfill
    \begin{minipage}[t]{0.48\textwidth}
        \centering

        \begin{tabularx}{\linewidth}{
            @{}
            >{\centering\arraybackslash}p{0.75cm}
            >{\centering\arraybackslash}X
            >{\centering\arraybackslash}p{1.65cm}
            @{}
        }
            \toprule

            \textbf{ID} &
            \textbf{Object Name} &
            \textbf{Frequency} \\

            \midrule

            \FreqRow{019}{Coaster}{50}
            \FreqRow{020}{Hammer}{50}
            \FreqRow{024}{Scanner}{50}
            \FreqRow{036}{Cabinet}{50}
            \FreqRow{039}{Mug}{50}
            \FreqRow{040}{Rack}{50}
            \FreqRow{044}{Microwave}{50}
            \FreqRow{046}{Alarm Clock}{50}
            \FreqRow{056}{Switch}{50}
            \FreqRow{062}{Plastic Box}{50}
            \FreqRow{063}{Table Trash Bin}{50}
            \FreqRow{070}{Payment Sign}{50}
            \FreqRow{072}{Electronic Scale}{50}
            \FreqRow{074}{Display Stand}{50}
            \FreqRow{076}{Bread Basket}{50}
            \FreqRow{078}{Phone Stand}{50}
            \FreqRow{080}{Pill Bottle}{50}
            \FreqRow{099}{Fan}{50}
            \FreqRow{100}{Seal}{50}
            \FreqRow{102}{Roller}{50}
            \FreqRow{105}{Sauce Can}{50}
            \FreqRow{106}{Skillet}{50}
            \FreqRow{114}{Bottle}{50}

            \bottomrule
        \end{tabularx}
    \end{minipage}

    \endgroup
\end{table*}

\begin{table}[t]
    \centering
    \caption{Representative RoboTwin 2.0 tasks and their
corresponding operation types for assessing the impact
of distractors on manipulation performance.}
    \label{tab:representative_tasks}

    \begingroup

    \normalfont
    \small
    \renewcommand{\arraystretch}{1.08}
    \setlength{\extrarowheight}{0pt}

    \setlength{\tabcolsep}{6pt}

    \setlength{\arrayrulewidth}{0.3pt}
    \setlength{\heavyrulewidth}{0.9pt}
    \setlength{\lightrulewidth}{0.4pt}
    \setlength{\cmidrulewidth}{0.3pt}
    \setlength{\aboverulesep}{1.0pt}
    \setlength{\belowrulesep}{1.0pt}
    \arrayrulecolor{black}

    \begin{tabularx}{\columnwidth}{
        @{\hspace{6pt}}
        >{\raggedright\arraybackslash}
            p{\dimexpr4.15cm-12pt\relax}
        |
        >{\raggedright\arraybackslash}X
        @{\hspace{6pt}}
    }
        \toprule

        \textbf{Task Name} &
        \textbf{Operation Type} \\

        \midrule

        handover\_block &
        Handover \\

        pick\_dual\_bottles &
        Dual-object grasping \\

        rotate\_qrcode &
        Rotation \\

        beat\_block\_hammer &
        Tool use \\

        place\_cans\_plasticbox &
        Container placement \\

        click\_bell &
        Button pressing \\

        place\_object\_stand &
        Stand placement \\

        move\_stapler\_pad &
        Object relocation \\

        grab\_roller &
        Grasping \\

        stack\_blocks\_two &
        Stacking \\

        \bottomrule
    \end{tabularx}

    \endgroup
\end{table}

\begin{table*}[t]
    \centering
    \caption{Success rates and average SR drops for the 37 object categories in RoboTwin 2.0, with an overall SR of 76.0 in Clean scenes.}
    \label{tab:distractor_drop}

    \begingroup

    \normalfont
    \small
    \renewcommand{\arraystretch}{1.08}
    \setlength{\extrarowheight}{0pt}
    \setlength{\tabcolsep}{3pt}

    \setlength{\arrayrulewidth}{0.3pt}
    \setlength{\heavyrulewidth}{0.9pt}
    \setlength{\lightrulewidth}{0.4pt}
    \setlength{\cmidrulewidth}{0.3pt}
    \setlength{\aboverulesep}{1pt}
    \setlength{\belowrulesep}{1pt}
    \arrayrulecolor{black}

    \definecolor{DropStrong}{HTML}{F7CBA2}
    \definecolor{DropLight}{HTML}{FDE9CF}

    \def\DropHigh#1{%
        \begingroup
        \setlength{\fboxsep}{0pt}%
        \colorbox{DropStrong}{%
            \makebox[1.20cm][c]{\strut\textbf{#1}}%
        }%
        \endgroup
    }

    \def\DropLow#1{%
        \begingroup
        \setlength{\fboxsep}{0pt}%
        \colorbox{DropLight}{%
            \makebox[1.20cm][c]{\strut\textbf{#1}}%
        }%
        \endgroup
    }

    \def\DropGapA{\dimexpr(\textwidth-10.30cm)*36/200\relax}
    \def\DropGapB{\dimexpr(\textwidth-10.30cm)*22/200\relax}
    \def\DropGapC{\dimexpr(\textwidth-10.30cm)*42/200\relax}

    \begin{tabular*}{\textwidth}{
        @{}
        >{\centering\arraybackslash}p{0.60cm}
        @{\hspace{\DropGapA}}
        >{\raggedright\arraybackslash}p{2.20cm}
        @{\hspace{\DropGapB}}
        >{\centering\arraybackslash}p{0.85cm}
        @{\hspace{\DropGapC}}
        >{\centering\arraybackslash}p{1.20cm}
        @{}p{0.60cm}@{}
        >{\centering\arraybackslash}p{0.60cm}
        @{\hspace{\DropGapA}}
        >{\raggedright\arraybackslash}p{2.20cm}
        @{\hspace{\DropGapB}}
        >{\centering\arraybackslash}p{0.85cm}
        @{\hspace{\DropGapC}}
        >{\centering\arraybackslash}p{1.20cm}
        @{}
    }

        \cmidrule[\heavyrulewidth]{1-4}
        \cmidrule[\heavyrulewidth]{6-9}

        \textbf{ID} &
        \textbf{Object Name} &
        \textbf{SR} &
        $\boldsymbol{\Delta\mathrm{SR}\!\downarrow}$ &&
        \textbf{ID} &
        \textbf{Object Name} &
        \textbf{SR} &
        $\boldsymbol{\Delta\mathrm{SR}\!\downarrow}$ \\

        \cmidrule[\lightrulewidth]{1-4}
        \cmidrule[\lightrulewidth]{6-9}

        047 & Mouse & 57.0 & \DropHigh{19.0} &&
        021 & Cup & 66.0 & \DropLow{10.0} \\

        081 & Playing Cards & 58.0 & \DropHigh{18.0} &&
        112 & Tea Box & 66.0 & \DropLow{10.0} \\

        005 & French Fries & 59.0 & \DropHigh{17.0} &&
        018 & Microphone & 67.0 & \DropLow{9.0} \\

        105 & Sauce Can & 59.0 & \DropHigh{17.0} &&
        070 & Payment Sign & 67.0 & \DropLow{9.0} \\

        075 & Bread & 60.0 & \DropHigh{16.0} &&
        078 & Phone Stand & 67.0 & \DropLow{9.0} \\

        041 & Shoe & 61.0 & \DropHigh{15.0} &&
        110 & Basket & 67.7 & 8.3 \\

        071 & Can & 61.0 & \DropHigh{15.0} &&
        008 & Tray & 67.7 & 8.3 \\

        001 & Bottle & 62.0 & \DropHigh{14.0} &&
        046 & Alarm Clock & 68.0 & 8.0 \\

        057 & Toy Car & 62.0 & \DropHigh{14.0} &&
        063 & Table Trash Bin & 68.0 & 8.0 \\

        077 & Phone & 62.0 & \DropHigh{14.0} &&
        114 & Bottle & 68.0 & 8.0 \\

        050 & Bell & 63.0 & \DropHigh{13.0} &&
        024 & Scanner & 69.0 & 7.0 \\

        080 & Pill Bottle & 63.0 & \DropHigh{13.0} &&
        074 & Display Stand & 69.0 & 7.0 \\

        006 & Hamburg & 64.0 & \DropHigh{12.0} &&
        099 & Fan & 69.0 & 7.0 \\

        048 & Stapler & 64.0 & \DropHigh{12.0} &&
        072 & Electronic Scale & 70.0 & 6.0 \\

        102 & Roller & 64.0 & \DropHigh{12.0} &&
        019 & Coaster & 72.0 & 4.0 \\

        039 & Mug & 65.0 & \DropHigh{11.0} &&
        062 & Plastic Box & 72.0 & 4.0 \\

        076 & Bread Basket & 65.0 & \DropHigh{11.0} &&
        002 & Bowl & 73.0 & 3.0 \\

        100 & Seal & 65.0 & \DropHigh{11.0} &&
        003 & Plate & 73.0 & 3.0 \\

        007 & Shoe Box & 65.3 & \DropHigh{10.7} &&
        - & - & - & - \\

        \cmidrule[\heavyrulewidth]{1-4}
        \cmidrule[\heavyrulewidth]{6-9}

    \end{tabular*}
    \endgroup
\end{table*}

\begin{figure*}[t]
    \centering
    \includegraphics[width=0.95\textwidth]{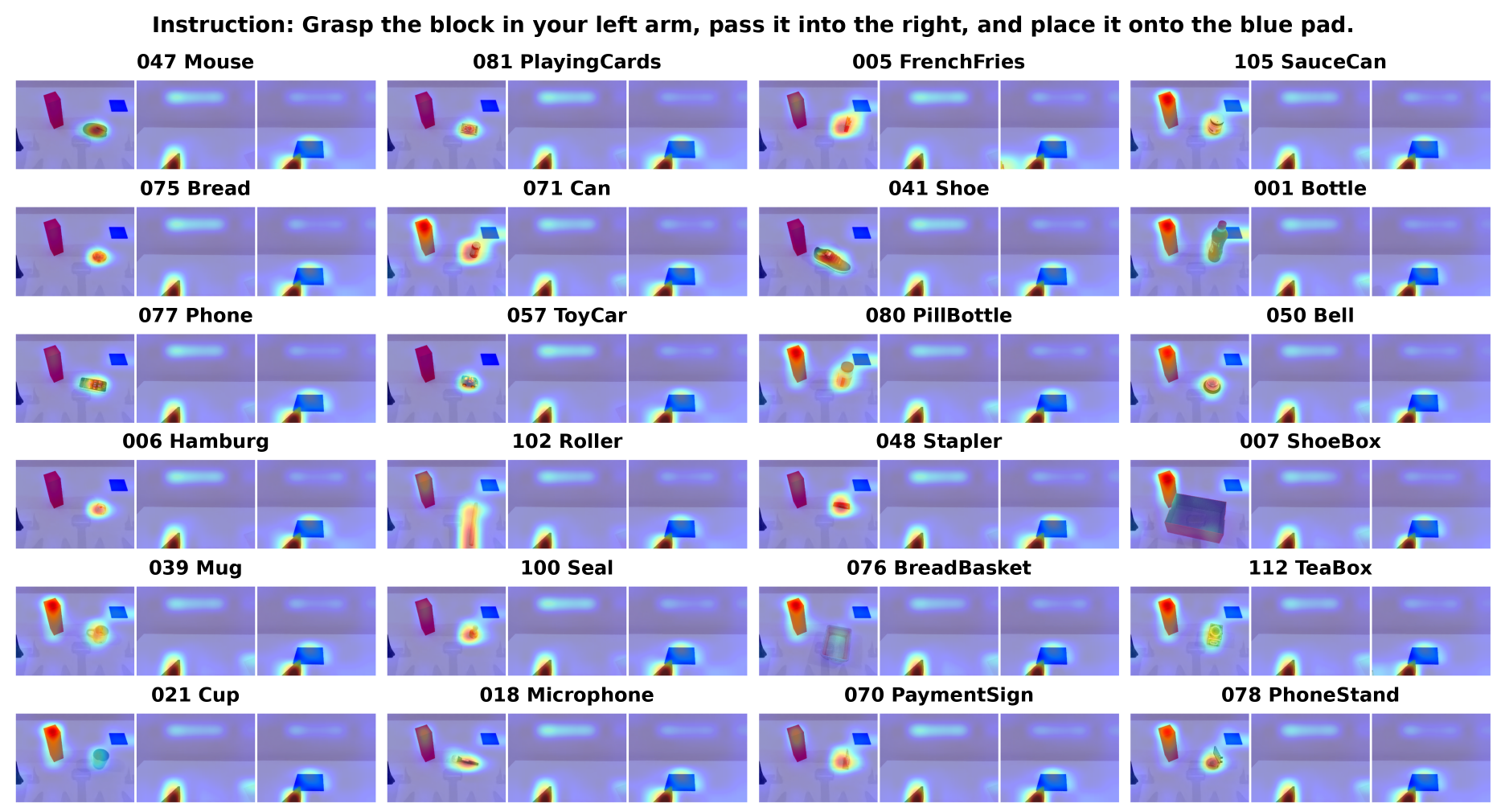}

    \caption{Attention visualizations for the 24 selected distractor categories in the handover\_block task.
    Each category is labeled with its object ID and name, and its attention responses are shown from three camera views under the shared instruction displayed at the top.}
    \label{fig:attention_bias}
\end{figure*}

\section{Additional Implementation Details}
\label{app:implementation}
This section further elaborates on the COPC method, detailing key aspects of its implementation.

\subsection{Layer Selection and Visual-Head Calibration}
\label{app:layer_head_selection}

\noindent\textbf{Layer Selection.}
To support candidate saliency construction and subsequent attention recalibration, COPC specifies two sets of layers: saliency generation layers and intervention layers. The former are used to extract visual attention responses under auxiliary instructions to construct the candidate saliency map $M$, while the latter are used to perform attention reweighting during policy inference. Both layer sets are determined before formal evaluation, and the selection is informed by attention analyses of 50 tasks in RoboTwin 2.0 under the Clean+Irregular setting. Specifically, LingBot-VLA 2.0 uses Layers 24--31 for saliency generation and Layers 28--35 for intervention. For $\pi_{0.5}$, the corresponding layer ranges are Layers 3--8 and Layers 7--10. LingBot-VA uses Layers 4, 15, 27, 28, and 29 for saliency generation, and Layers 27--29 for intervention, while WSA uses Layers 1--6 and Layers 0--2, respectively. The selection configurations remain fixed during formal evaluation.

\noindent\textbf{Visual-Head Calibration and Selection.}
To identify visual attention heads for saliency extraction, we perform calibration for each model before formal policy inference. For LingBot-VLA 2.0, we use the raw attention mass assigned to visual tokens by instruction queries as the scoring criterion, retaining heads with scores no lower than the mean score of all heads in the corresponding layer. For $\pi_{0.5}$ and WSA, we retain two and four attention heads in each saliency generation layer, respectively. For LingBot-VA, four cross-attention heads are retained in each generation layer. The resulting head selections are frozen and reused for saliency extraction during subsequent policy inference.

\subsection{Multi-Prompt Saliency Construction}
\label{app:saliency_construction}

\noindent\textbf{Auxiliary Prompt Construction.}
As described in Section~\ref{subsec:copc}, COPC constructs the candidate saliency map using visual attention responses elicited by multiple auxiliary instructions. To this end, we collect task-instantiated instructions from all tasks in RoboTwin 2.0, remove duplicates, and aggregate the remaining instructions into a global cross-task instruction pool. During each inference, $N$ auxiliary instructions are randomly sampled from this pool. Unless otherwise specified in the hyperparameter analysis, we use $N=3$.

\noindent\textbf{Attention Extraction and Aggregation.}
For each auxiliary instruction, COPC obtains language-conditioned visual responses from the preselected saliency generation layers and attention heads through the corresponding attention interface of each model. Depending on the attention interface, these responses are obtained either by directly extracting language-to-visual attention probabilities or by constructing corresponding visual attributions through spatial normalization. The responses are then averaged over the instruction-body tokens, followed by averaging across the selected attention heads within each generation layer and equal-weight averaging across the generation layers, yielding the visual response map $F_n$ for the corresponding instruction.

\noindent\textbf{Saliency Normalization and Aggregation.}
For each auxiliary prompt, we apply min--max normalization
jointly over visual tokens from all camera views to ensure
comparable response scales:
\begin{equation}
    \hat{F}_{n,k}
    =
    \frac{
        F_{n,k}-\min_{j\in\mathcal{V}_t}F_{n,j}
    }{
        \max_{j\in\mathcal{V}_t}F_{n,j}
        -
        \min_{j\in\mathcal{V}_t}F_{n,j}
        +\epsilon
    },
    \label{eq:saliency-minmax}
\end{equation}
where $\mathcal{V}_t=\bigcup_{c=1}^{N_c}\mathcal{V}_t^c$ denotes the visual tokens across all camera views, and $\epsilon=10^{-6}$ is a small constant for numerical stability. We then perform Top-$\rho$ selection independently within each camera view, retaining approximately a $\rho$ proportion of high-response visual tokens. Let $K_c$ denote the number of selected tokens in view $c$, and let $\mathcal{I}_n^c$ denote their indices:
\begin{equation}
    \mathcal{I}_n^c
    =
    \operatorname{TopKIndices}
    \left(
        \hat{F}_n^c,K_c
    \right).
    \label{eq:per-view-toprho}
\end{equation}
The sparse saliency map is then constructed by retaining the normalized response values of selected tokens and setting the remaining values to zero:
\begin{equation}
    S_{n,k}^c
    =
    \begin{cases}
        \hat{F}_{n,k}^c, & k\in\mathcal{I}_n^c,\\
        0, & \text{otherwise}.
    \end{cases}
    \label{eq:sparse-saliency}
\end{equation}
Finally, the sparse saliency maps are averaged across auxiliary prompts to obtain the aggregated candidate saliency map $M$, as defined in Eq.~\ref{eq:aggregated-saliency}.

\subsection{Instruction-Conditioned Region Protection}
\label{app:region_protection}
\noindent\textbf{Multi-View Segmentation and Pixel-to-Token Mapping.}
As described in Section~\ref{subsec:copc}, we obtain the task-region mask $U_t^c$ for each camera view using the task instruction. The masks are then aligned with the image preprocessing and spatial token layout of each model to establish the correspondence between pixel-level task regions and visual tokens. Accordingly, the spatial region $\Omega_k^c$ corresponding to each visual token is determined, providing the basis for subsequent task-region coverage computation.

\noindent\textbf{Task-Region Coverage Computation.}
Based on this spatial correspondence, we compute the task-region coverage $R_k$ for each visual token, as defined in Eq.~\ref{eq:task-region-coverage}. This coverage provides task-conditioned protection information for subsequent attention reweighting.

\subsection{Mass-Preserving Attention Reweighting}
\label{app:reweighting_inference}
\noindent\textbf{Attention Reweighting Implementation.}
Given the candidate saliency map $M$ and the task-region coverage map $R$, COPC computes the attenuation factors for visual tokens according to Eq.~\ref{eq:exponential-attenuation}. Subsequently, attention reweighting is applied within the predefined intervention scope of each model. Following Eq.~\ref{eq:reweighted-attention}, normalization is performed over the corresponding target visual keys for each intervened query and head to preserve the original visual attention mass. The original attention mask constraints are also maintained.

\noindent\textbf{Model-Specific Inference.}
COPC is integrated into each model's native inference pipeline through its attention interface. The recalibrated attention is used for subsequent feature computation and the native action-generation process, while all pretrained model parameters remain frozen. The same mass-preserving reweighting rule is applied at model-specific attention sites to accommodate different architectures. The overall framework is illustrated in Fig.~\ref{fig:copc_framework}.

\section{Distractor Selection and Categorization}
\label{app:distractor_selection}
This section provides further details on the distractor selection and categorization process in RoboTwin 2.0.

\noindent\textbf{Frequency-Based Candidate Selection.}
Following the frequency-based screening described in the main paper, Table~\ref{tab:frequency_candidates} provides the object IDs, names, and occurrence frequencies of the 46 selected candidate categories. For ease of reference, we organize the candidate categories into two side-by-side panels.

\noindent\textbf{Feasibility Filtering and Performance-Based Selection.}
We further assess the scene-generation feasibility of the 46 object categories retained by frequency-based filtering, leaving 37 for the subsequent performance analysis. To assess the effect of distractor categories on manipulation performance, we select 10 representative tasks from RoboTwin 2.0 that cover a range of operation types. The selected tasks and their operation types are listed in Table~\ref{tab:representative_tasks}. For each selected task, we pair a Clean scene with a Bias scene, following the protocol described in the main paper. The baseline policy achieves an overall success rate of 76.0 in Clean scenes. Based on these evaluations, we calculate the SR under Bias scenes and the corresponding mean SR drop for each distractor category. We retain 24 categories with a mean SR drop of at least 9.0, and results are summarized in Table~\ref{tab:distractor_drop}.

\noindent\textbf{Attention Bias Analysis and Categorization.}
To further examine whether the selected distractors attract the model's visual attention, we analyze the $\mathcal{A}^{L\rightarrow V}$ responses for the 24 retained object categories. As shown in Fig.~\ref{fig:attention_bias}, the model exhibits relatively high visual attention responses in the regions occupied by these task-irrelevant objects. Meanwhile, the model continues to attend to task-relevant regions. Finally, the 24 distractor categories are grouped into four classes based on their physical forms, with the corresponding categorization results presented in Table~\ref{tab:distractor_taxonomy} in the main paper.

\end{document}